\documentclass[10pt,twocolumn,letterpaper]{article}
\ifdefined\pdfminorversion \pdfminorversion=7 \fi
\usepackage{cvpr}
\usepackage{bm,multirow,microtype}
\usepackage[hidelinks]{hyperref}
\usepackage{tikz}
\usetikzlibrary{calc}

\newcommand{\bb}[1]{\mathbf{#1}}
\let\mathboldsymbol\bm
\renewcommand{\bm}[1]{\ensuremath{\mathboldsymbol{#1}}}

\newcommand{\pub}[1]{{\color{gray}\tiny{[{#1}]}}}

\title{ActionTTT: Geometry-Grounded Test-Time Training for Driving Action Models}
\author{%
    YiZhan Qu\textsuperscript{1,2,*,\textdaggerdbl}\quad
    Ziming Liu\textsuperscript{2,*,\textdagger}\quad
    Di Yang\textsuperscript{3}\quad
    Qinghong Sun\textsuperscript{2}\\
    Leichen Wang\textsuperscript{2}\quad
    Hao Sun\textsuperscript{2}\quad
    Guangyu Gao\textsuperscript{4}\quad
    Junliang Xing\textsuperscript{5}\\[4pt]
    {\small \textsuperscript{1}Tongji University, Shanghai, China\quad
    \textsuperscript{2}Bosch Research, Shanghai, China}\\
    {\small \textsuperscript{3}University of Science and Technology of China, Hefei, China}\\
    {\small \textsuperscript{4}Beijing Institute of Technology, Beijing, China\quad
    \textsuperscript{5}Tsinghua University, Beijing, China}}
\date{}

\begin{document}

\maketitle

\begin{tikzpicture}[remember picture, overlay]
  \node[anchor=north west, inner sep=0pt, xshift=58pt, yshift=-28pt] at (current page.north west) {%
    \includegraphics[height=1.8cm, keepaspectratio]{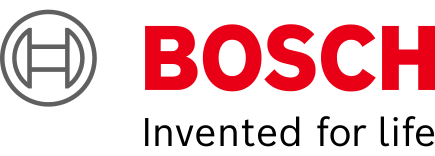}%
  };
\end{tikzpicture}

\begingroup
\renewcommand{\thefootnote}{\fnsymbol{footnote}}
\footnotetext[1]{Equal contribution.}
\footnotetext[2]{Corresponding author.}
\footnotetext[3]{This work was completed during an internship at Bosch Research.}
\endgroup

\begin{abstract}
Pretrained driving models, including end-to-end planners, vision--language--action models, and world action models, can generate ego trajectories that appear plausible yet conflict with the estimated obstacle geometry in a test scene.
While trajectory–obstacle conflicts can be measured before execution without labels, obstacle penalties alone do not specify road-compliant, intent-preserving trajectory corrections. Existing test-time training methods often rely on indirect objectives rather than explicit geometric clearance feedback, and traditional test-time optimization can push trajectories off the road because it lacks scene priors.
We propose \textbf{ActionTTT}, a geometry-driven test-time training framework that freezes the pretrained action model, retains its original decoder for a reference trajectory, and adds a lightweight TTT trajectory head on the backbone features.
Crucially, offline training supervises the post-update trajectory with ground-truth driving examples by backpropagating through a single network parameter update, teaching the head how to translate geometric feedback into trajectory–scene-consistent corrections.
For camera-only input, \textbf{DepthTTT} lifts 2D images to 3D metric obstacle points through a one-step depth-head update under odometry-scaled reprojection.
\textbf{PointAhead} forecasts 4D time-indexed obstacle points, aligning geometric feedback with future waypoints and accounting for space vacated by moving traffic. 
On NAVSIM and Bench2Drive, ActionTTT reaches state-of-the-art performance and reduces closed-loop collisions.
\end{abstract}

\section{Introduction}

\begin{figure}[t]
    \centering
    \includegraphics[width=0.9\linewidth]{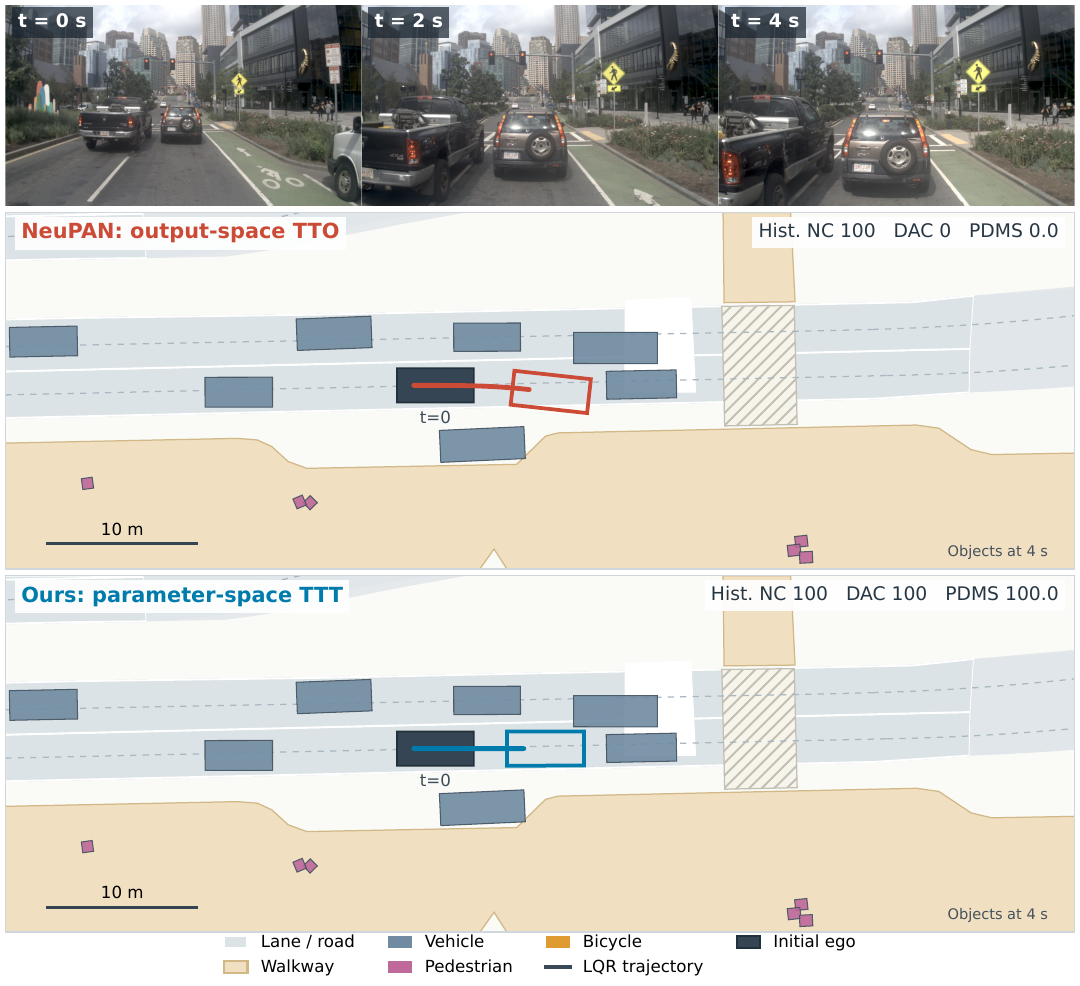}
    \caption{Pre-execution trajectory correction on NAVSIM. Top: front camera at $t = 0$, 2, 4\,s. Middle: NeuPAN \citep{NeuPAN-TRO-2025} shifts waypoints in output space and leaves the drivable area (DAC=0). Bottom: ActionTTT updates head weights and keeps the ego in its lane (DAC=100).}
    \label{fig:teaser}
\end{figure}

Autonomous driving models of diverse architectures converge on one execution interface: a multi-second ego trajectory sent to the controller. 
End-to-end planners regress it directly from sensors \citep{uniAD-CVPR-2023,VAD-ICCV-2023,DiffusionDrive-CVPR-2025}. 
Vision--language--action (VLA) models condition it on vision and language encoders \citep{LLaMA-arXiv-2023,Qwen-arXiv-2023,DINOv2-TMLR-2024,CLIP-ICML-2021,BLIP-2-ICML-2023} to decode commands or waypoints \citep{DriveGPT4-V2-CVPR-2025,Senna-arXiv-2024,SimLingo-CVPR-2025,ORION-ICCV-2025,OpenDriveVLA-arXiv-2025}. World action models read it from predicted rollouts \citep{genAD-ECCV-2024,Cosmos-arXiv-2025,UniWorld-VLA-arXiv-2026,worldmodels-survey-arXiv-2025}. 
Offline training gives these models rich driving priors, yet high average accuracy across a dataset does not ensure that every trajectory is executable in the current test scene. 
For example, a predicted trajectory may intersect the path of a vehicle cutting into the ego lane.
Such conflicts can arise even without a domain shift. This motivates pre-execution correction using the estimated obstacle geometry of the scene.

Crucially, driving inference need not wait for post-execution rewards or human labels. 
Unlike manipulation VLAs that adapt only after observing task progress or outcome feedback \citep{EVOLVEVLA-arXiv-2025,TTVLA-arXiv-2026}, a vehicle can check before execution whether its candidate trajectory violates obstacle clearance \citep{uniAD-CVPR-2023,NeuPAN-TRO-2025}. 
Detecting such a conflict is easy, but resolving it well is not. 
An obstacle penalty only says that the trajectory comes too close to an obstacle, not whether the vehicle should steer within its lane, slow down, or keep its course. 
As shown in Fig.~\ref{fig:teaser}, simply pushing the waypoints away from the obstacle can therefore drive the ego off the road or force abrupt braking.

Existing inference-time methods each solve only half of this problem. 
Learned refiners \citep{MPA-NeurIPS-2025,DiffRefiner-AAAI-2026} and proposal selectors \citep{TOAD-arXiv-2026,BridgeSim-arXiv-2026} keep network weights fixed at test time.
Test-time training (TTT) updates parameters per input \citep{TTT-ICML-2020,TTTMAE-NeurIPS-2022,TTTLayers-arXiv-2024,T2Mem-arXiv-2026}, yet driving TTT optimizes statistical proxies such as cluster entropy or cross-modal distillation \citep{Centaur-arXiv-2025,RoboDriveVLM-arXiv-2025} that do not measure clearance, and stepping at test time on weights trained by supervision alone is step-size sensitive. 
Conversely, classical test-time optimization in direct visual odometry \citep{QuadrifocalDDVO-IJRR-2010,ICFCESM-IROS-2013,LSDSLAM-ECCV-2014,DSO-TPAMI-2018,HybridStereoVO-IROS-2022,HDVO-TIV-2026} and point-level planning \citep{uniAD-CVPR-2023,NeuPAN-TRO-2025} minimizes explicit geometric residuals via Gauss--Newton or solver iterations \citep{GaussianNewton-2008,ESM-ICRA-2004}, 
but obstacle penalties alone do not specify how to maintain road compliance and driving intent during correction.
This raises our central question: can a trajectory decoder learn not only what trajectory to predict, but how to turn pre-execution geometric feedback into a road-compliant correction?

\begin{figure*}[t]
    \centering
    \includegraphics[width=0.9\linewidth]{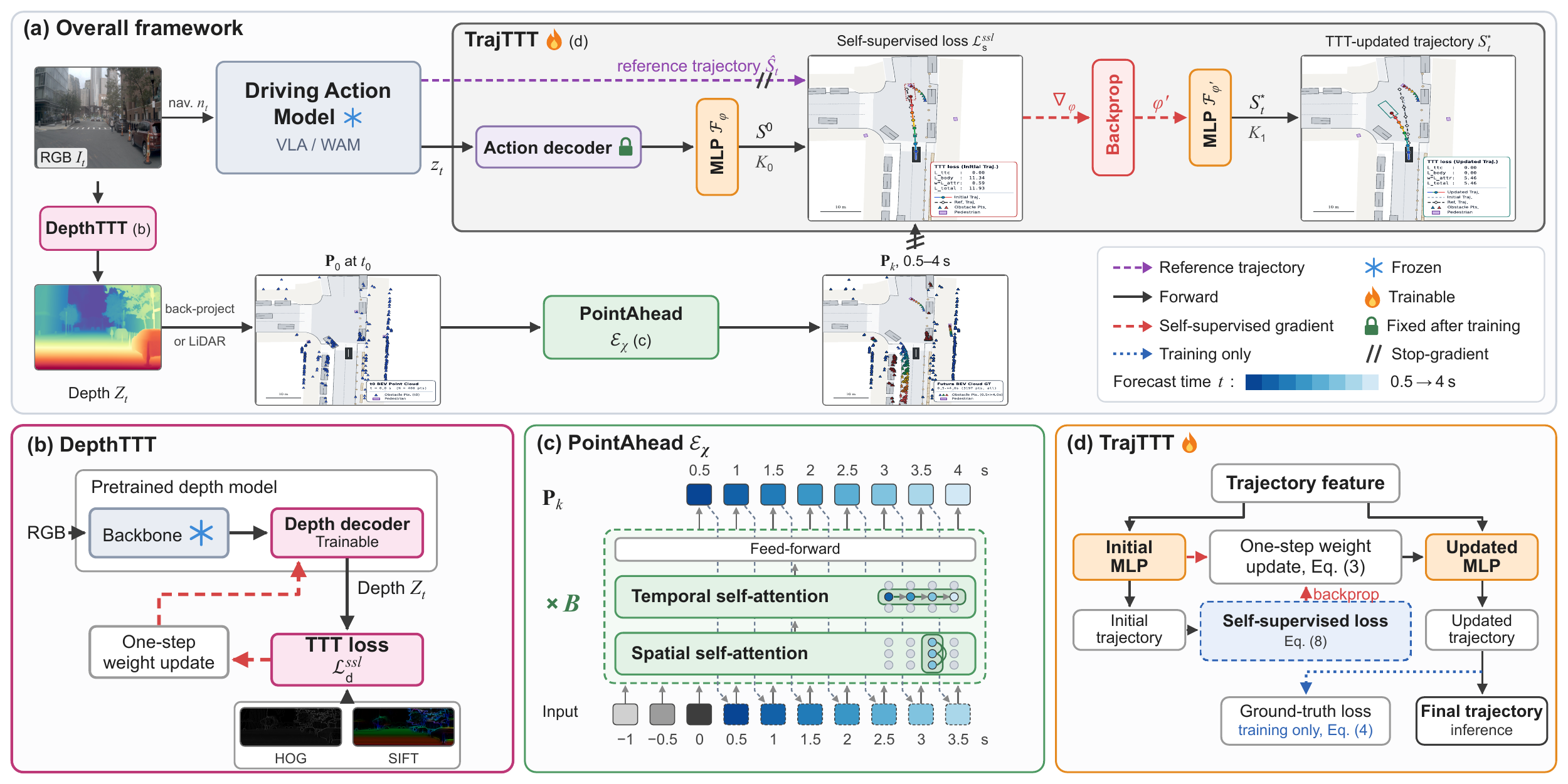}
    \caption{Overview of ActionTTT. (a) A frozen driving action model outputs scene features and a reference trajectory. In TrajTTT, a learnable action decoder and the TTT MLP predict an initial trajectory; the self-supervised loss on the reference, the initial trajectory, and the forecast points in BEV drives one backpropagation step, and the updated MLP outputs the corrected trajectory. DepthTTT or LiDAR provides metric points at $t_0$, and PointAhead forecasts them over 0.5--4\,s (blue shades: forecast time). (b) DepthTTT freezes the pretrained depth backbone and updates the depth decoder in one step using a self-supervised loss with HOG and SIFT descriptors. (c) PointAhead stacks blocks of spatial self-attention over point slots and causal temporal self-attention over steps, and feeds each predicted point cloud back as the input of the next step. (d) In TrajTTT, the initial MLP predicts an initial trajectory; one weight update on the self-supervised loss yields an updated MLP, whose trajectory is executed at inference and supervised by the ground-truth loss during training.}
    \label{fig:pipeline}
\end{figure*}

We answer this question with \textbf{ActionTTT}, a \textit{physical test-time training} framework (Fig.~\ref{fig:pipeline}) that updates weights before execution using geometrically grounded feedback.
ActionTTT freezes the pretrained action model, retains its original decoder to predict a reference trajectory, and adds a lightweight TTT trajectory head on the backbone features. 
On each frame, the new head predicts an initial trajectory, takes one weight gradient step to balance reference anchoring against obstacle clearance, and decodes the corrected trajectory. 
Offline training supervises this post-update output with expert trajectories by backpropagating through the inner step \citep{MAML-ICML-2017,TTTDiscover-arXiv-2026}. 
To first order in output space, the weight step acts as a descent step on the geometric loss preconditioned by the scene-conditioned tangent kernel of the head. Expert supervision teaches this kernel to turn local obstacle repulsion into a coordinated, road-compliant adjustment conditioned on the backbone's scene features. 
Reference anchoring discourages unnecessary deviations from the pretrained trajectory.
Adapted parameters are reset after each frame, and the trajectory correction itself requires two forward passes and one backward pass of the lightweight head.

Pre-execution geometric feedback requires lifting observations into the 4D metric space-time of a multi-second trajectory. 
Internal spatial tokens \citep{LLaVA-3D-arXiv-2025,SpatialVLA-RSS-2025,GeoVLA-arXiv-2025} and pixel- or latent-space world models \citep{genAD-ECCV-2024,UniWorld-VLA-arXiv-2026,JEPA-LeCun-2022,VJEPA2-arXiv-2025} do not output future obstacle coordinates in meters, monocular depth models suffer spatially non-uniform scale drift on unseen cameras \citep{metric3d-ICCV-2023,zoedepth-arxiv-2023,depthanythingv2-NeurIPS-2024,depthanything3-arXiv-2025,dinov3-arxiv-2025}, and checking a multi-second trajectory against static $t_0$ points \citep{NeuPAN-TRO-2025} freezes departing vehicles in the lane as ghost obstacles. 
ActionTTT bridges this gap without modifying the action model: on camera-only setups, \textbf{DepthTTT} lifts 2D views to 3D metric points via the same one-step update under odometry-scaled reprojection, and \textbf{PointAhead} lifts 3D point history to a 4D metric obstacle field, checking each waypoint at its matching future time and freeing space vacated by moving traffic.

Our contributions are as follows:
\begin{itemize}
\item \textbf{Physical test-time training for trajectory correction.} ActionTTT adds a lightweight TTT trajectory head onto a frozen action model and trains it through one geometric weight step, shaping its scene-conditioned tangent kernel to turn obstacle conflicts into road-compliant, intent-preserving corrections.
\item \textbf{2D--3D--4D metric obstacle field.} Without altering the action model, DepthTTT lifts 2D camera views to 3D metric points via odometry-scaled one-step reprojection updates, and PointAhead lifts 3D point sets to a 4D metric obstacle field, releasing the ghost obstacles of static $t_0$ checks.
\item \textbf{Multi-family and causal validation.} Across end-to-end planners, VLAs, and world action models, ActionTTT reaches 94.8 PDMS on NAVSIM, improves identical-capacity static heads, outperforms output-space trajectory optimizers, and cuts closed-loop collisions on Bench2Drive.
\end{itemize}

\section{Related Work}

\noindent\textbf{Action models for driving.} End-to-end planners regress ego trajectories from sensors \citep{uniAD-CVPR-2023,VAD-ICCV-2023,transfuser-PAMI-2023} via generative \citep{genAD-ECCV-2024,DiffusionDrive-CVPR-2025} or scoring \citep{hydraMDP-CVPR-2024} heads. Following robot policies \citep{RT-2-CoRL-2023,OpenVLA-CoRL-2025}, driving VLAs align visual tokens with an LLM \citep{omnidriveQformer3d-CVPR-2025,ORION-ICCV-2025} to decode commands or trajectories \citep{OpenDriveVLA-arXiv-2025,EMMA-arXiv-2024,OpenEMMA-WACV-2024,MAPLM-CVPR-2024}, adding adaptive reasoning \citep{AutoVLA-NeurIPS-2025}, latent actions \citep{LatentVLA-arXiv-2026}, open data \citep{impromptuVLA-NIPS-2025}, or preference post-training \citep{IRL-VLA-arXiv-2025,driveDPO-arxiv-2025}, while world action models read trajectories from predicted rollouts \citep{genAD-ECCV-2024,UniWorld-VLA-arXiv-2026,cosmos-transfer1}. Benchmarks emphasize scene reasoning \citep{DriveBench-arXiv-2025,NuScenes-SpatialQA-arXiv-2025}, geometry remains implicit in features \citep{LLaVA-3D-arXiv-2025,SpatialVLA-RSS-2025,GeoVLA-arXiv-2025}, and fast variants trade accuracy for latency \citep{LightVLA-arXiv-2025,DivPrune-CVPR-2025,FastDriveVLA-arXiv-2025,NVILA-CVPR-2025,LLaVA-Mini-ICLR-2025,InternVLA-N1-arXiv-2025}. ActionTTT freezes any of these models, uses its original decoder for reference anchoring, and adds a lightweight TTT head to resolve metric geometric conflicts.

\noindent\textbf{Trajectory refinement and post-processing.} Learned refiners post-process trajectories with residual \citep{MPA-NeurIPS-2025} or diffusion \citep{DiffRefiner-AAAI-2026} networks whose weights stay fixed at inference. Coordinate-space optimizers shift waypoints under geometric costs using raw points in NeuPAN \citep{NeuPAN-TRO-2025}, predicted occupancy in UniAD \citep{uniAD-CVPR-2023}, or LLM-paired MPC \citep{LanguageMPC-arXiv-2025,VLM-MPC-arXiv-2024,OnboardLLM-RSS-2025}. Sampling and selection methods also keep weights static, searching under a frozen scorer in TOAD \citep{TOAD-arXiv-2026} or truncated Q-values in BridgeSim \citep{BridgeSim-arXiv-2026}. Instead of fixed-weight post-processing or Euclidean waypoint pushes, ActionTTT corrects trajectories in weight space via one pre-execution gradient step under reference-anchoring and clearance feedback.

\noindent\textbf{Test-time training and optimization.} TTT adapts parameters per test input on self-supervised losses \citep{TTT-ICML-2020}, building on fast weights \citep{FastWeights-NeurIPS-2016} via feature alignment \citep{TTTPP-NeurIPS-2021}, masked reconstruction \citep{TTTMAE-NeurIPS-2022}, video \citep{TTTVideo-JMLR-2025}, TTT layers \citep{TTTLayers-arXiv-2024,Titans-NeurIPS-2025}, or single-instance RL \citep{TTTDiscover-arXiv-2026}. Robot policies adapt fast weights for context \citep{RoboTTT-arXiv-2026}, memory \citep{T2Mem-arXiv-2026}, or post-execution progress and rewards \citep{EVOLVEVLA-arXiv-2025,TTVLA-arXiv-2026}; driving methods minimize cluster entropy \citep{Centaur-arXiv-2025}, cross-modal distillation \citep{RoboDriveVLM-arXiv-2025}, or observed-future errors \citep{T4P-CVPR-2024,MetaDAT-ICRA-2026}, all relying on proxies or post-execution signals. Classical test-time optimization (TTO) instead minimizes direct geometric residuals, such as photometric reprojection in visual odometry \citep{DSO-TPAMI-2018,HDVO-TIV-2026} or point clearance \citep{NeuPAN-TRO-2025}, but iterates in output space without learned priors and is ill-conditioned in textureless regions. Learned solvers \citep{BANet-ICLR-2019,DeepV2D-ICLR-2020} and update rules \citep{L2O-NeurIPS-2016} still iterate on outputs, whereas meta-trained TTT \citep{MT3-AISTATS-2022,TTTLayers-arXiv-2024,T2Mem-arXiv-2026} retains proxy losses. ActionTTT unifies both via physical test-time training: meta-training a compact head through one weight step on pre-execution metric errors.

\noindent\textbf{Metric depth and 4D scene geometry.} Camera planners encode geometry implicitly in BEV features \citep{bevformer-TPAMI-2024,LSS-ECCV-2020,bevdepth-AAAI-2023} and occupancy grids \citep{uniAD-CVPR-2023,OccWAM-arXiv-2026}, whereas clearance checks need metric coordinates. Stereo depth requires overlapping baselines \citep{psmnet-CVPR-2018,IGEVstereo-CVPR-2023,foundationstereo-CVPR-2025}; monocular relative depth lacks scale \citep{DPT-CVPR-2021,depthanythingv2-NeurIPS-2024}, metric depth drifts on unseen cameras \citep{metric3d-ICCV-2023,zoedepth-arxiv-2023,unidepthv2,depthanything3-arXiv-2025}, and temporal reprojection is typically used only offline \citep{monodepth2-CVPR-2019,planedepth-CVPR-2023}. DepthTTT meta-trains the final prediction head of a frozen depth backbone through one online odometry-scaled reprojection step, and PointAhead forecasts ego-frame obstacle point sets over the horizon without altering the action model.

\section{Method}

\subsection{Action-Model Interface and Overview}
\label{subsec:formulation}

\noindent\textbf{Action-model interface.}
We use the current ($t_0$) ego frame and omit per-frame subscripts. The pretrained backbone $\mathcal{A}$ and original trajectory decoder $\mathcal{F}_0$ remain frozen. From past and current observations $\bb{o}$ and navigation instruction $\bb{n}$, they produce scene features $\bb{z}$ and the reference trajectory
\begin{equation}
    \bb{z}=\mathcal{A}(\bb{o},\bb{n}),\quad
    \hat{\bb{S}}=\mathcal{F}_0(\bb{z})=\{\hat{\bb{s}}_{1},\ldots,\hat{\bb{s}}_{T}\},
    \label{eq:action_model_interface}
\end{equation}
where $\hat{\bb{s}}_k=[x_k,y_k,\theta_k]^\mathsf{T}$ is the $k$-th future ego state. Rather than executing $\hat{\bb{S}}$ directly, ActionTTT uses $\hat{\bb{S}}$ to anchor the test-time loss and adds a parallel lightweight TTT trajectory head $\mathcal{F}_{\varphi}$ on $\bb{z}$ to correct geometric conflicts.

\noindent\textbf{4D metric obstacle field and pre-execution correction.}
To check a $T$-step trajectory in 4D space-time, ActionTTT builds a 4D metric obstacle field $\mathcal{P}=\{\bb{P}_{k}\}_{k=1}^{T}$ in the $t_0$ ego frame. On camera-only vehicles, \textbf{DepthTTT} (Sec.~\ref{subsec:depth}) lifts 2D images to 3D metric points $\bb{P}_0$ at $t_0$ by adapting the final depth head $\mathcal{D}_{\omega}$ of a frozen depth backbone (LiDAR provides $\bb{P}_0$ directly), and \textbf{PointAhead} $\mathcal{E}_{\chi}$ (Sec.~\ref{subsec:fpe}) lifts odometry-aligned 3D history $\{\bb{P}_{-j}\}_{j=0}^{h}$ into $\mathcal{P}$:
\begin{equation}
    \bb{S}^*=\mathcal{F}_{\varphi'}(\bb{z}),
    \quad
    \mathcal{P}=\mathcal{E}_{\chi}\big(\{\bb{P}_{-j}\}_{j=0}^{h}\big),
    \label{eq:reliable_action_mapping}
\end{equation}
where $\varphi'$ is adapted from $\varphi$ on $(\hat{\bb{S}},\mathcal{P})$ before execution (Sec.~\ref{subsec:trajttt}). Both $\mathcal{F}_{\varphi}$ and $\mathcal{D}_{\omega}$ share the same one-step protocol (Sec.~\ref{subsec:ttt-protocol}), while $\mathcal{A}$, $\mathcal{F}_0$, and $\chi$ remain fixed at inference.

\subsection{Physical Test-Time Training with Geometric Feedback}
\label{subsec:ttt-protocol}

Let $h_{\psi}$, with $\psi\in\{\varphi,\omega\}$, denote a lightweight head taking upstream feature $\bb{x}$ under label-free geometric context $\bb{c}$, where $\mathcal{L}^{ssl}(\bb{y};\bb{c})$ is a pre-execution geometric error in meters and $\mathcal{L}^{gt}(\bb{y},\bb{y}^{gt})$ is the offline ground-truth loss. On each frame, $h_{\psi}$ predicts $\bb{y}^0=h_{\psi}(\bb{x})$ ($K_0$), updates $\psi$ by one gradient step of fixed size $\eta$, and decodes $\bb{y}$ ($K_1$):
\begin{equation}
    \psi' = \psi-\eta\,\nabla_{\psi}\mathcal{L}^{ssl}\big(h_{\psi}(\bb{x});\bb{c}\big),\quad
    \bb{y} = h_{\psi'}(\bb{x}).
    \label{eq:ttt_step}
\end{equation}
Offline training supervises the post-update prediction,
\begin{equation}
    \psi^{*}=\arg\min_{\psi}\ \mathbb{E}_{(\bb{x},\bb{c},\bb{y}^{gt})\sim\mathcal{T}}
    \,\mathcal{L}^{gt}\big(h_{\psi'}(\bb{x}),\bb{y}^{gt}\big),
    \label{eq:offline_training}
\end{equation}
backpropagating through Eq.~\eqref{eq:ttt_step} with its second-order derivative as in MAML~\citep{MAML-ICML-2017} so $\psi^{*}$ learns both a good initial prediction and parameter sensitivities that turn $\nabla_{\psi}\mathcal{L}^{ssl}$ into a task-consistent correction. At inference, every frame starts from $\psi^{*}$ and discards $\psi'$ after outputting $\bb{y}$, avoiding drift at a cost of two forward passes and one backward pass of $h_{\psi}$.

\noindent\textbf{How training shapes the output-space correction.}
Classical geometric solvers such as direct visual odometry and NeuPAN~\citep{NeuPAN-TRO-2025} minimize reprojection or obstacle-clearance costs directly in output space via
\begin{equation}
    \bb{y}^{(n+1)}=\bb{y}^{(n)}-\bb{B}^{(n)}\,
    \nabla_{\bb{y}}\mathcal{L}^{ssl}\big(\bb{y}^{(n)};\bb{c}\big),
    \label{eq:output_tto}
\end{equation}
with a hand-specified positive semi-definite matrix $\bb{B}^{(n)}$ such as a Gauss--Newton inverse Hessian. Our weight update in Eq.~\eqref{eq:ttt_step} induces a learned step of the same form. Let $\bb{y}^{0}=h_{\psi}(\bb{x})$ and let $\bb{J}_{\psi}=\partial h_{\psi}(\bb{x})/\partial\psi$ denote the head Jacobian. By the chain rule, the backward pass gives $\psi'-\psi=-\eta\,\bb{J}_{\psi}^\mathsf{T}\nabla_{\bb{y}}\mathcal{L}^{ssl}(\bb{y}^{0};\bb{c})$; a first-order Taylor expansion of the second forward pass $h_{\psi'}(\bb{x})=\bb{y}^{0}+\bb{J}_{\psi}(\psi'-\psi)+O(\eta^{2})$ around $\psi$ then yields
\begin{equation}
    \bb{y}=\bb{y}^{0}-\eta\,\boldsymbol{\Theta}_{\psi}(\bb{x})\,
      \nabla_{\bb{y}}\mathcal{L}^{ssl}(\bb{y}^{0};\bb{c})+O(\eta^{2}),
    \label{eq:ttt_output_step}
\end{equation}
with the symmetric positive semi-definite tangent kernel $\boldsymbol{\Theta}_{\psi}(\bb{x})=\bb{J}_{\psi}\bb{J}_{\psi}^\mathsf{T}$. Inference never forms $\bb{J}_{\psi}$ or $\boldsymbol{\Theta}_{\psi}$ explicitly: running one backward pass ($\bb{J}_{\psi}^\mathsf{T}$) followed by the second forward pass ($\bb{J}_{\psi}$) applies $\boldsymbol{\Theta}_{\psi}(\bb{x})$ automatically. Since $(\nabla_{\bb{y}}\mathcal{L}^{ssl})^\mathsf{T}\boldsymbol{\Theta}_{\psi}\nabla_{\bb{y}}\mathcal{L}^{ssl}=\|\bb{J}_{\psi}^\mathsf{T}\nabla_{\bb{y}}\mathcal{L}^{ssl}\|_2^2\geq 0$, a small step strictly decreases $\mathcal{L}^{ssl}$ to first order on the current scene whenever $\nabla_{\psi}\mathcal{L}^{ssl}\neq\bb{0}$, unlike a frozen residual refiner. On its own, however, $\nabla_{\bb{y}}\mathcal{L}^{ssl}$ is purely local: an obstacle at step $k$ pushes only waypoint $k$, blind to road boundaries. In Eq.~\eqref{eq:ttt_output_step}, $\boldsymbol{\Theta}_{\psi}(\bb{x})$ determines how all output entries move together under that push. When $h_{\psi}$ is trained with supervision alone, $\boldsymbol{\Theta}_{\psi}(\bb{x})$ is never shaped for adaptation, so a test-time step can distort the output. Training through Eq.~\eqref{eq:offline_training} instead supervises the post-step prediction directly, teaching $\boldsymbol{\Theta}_{\psi}(\bb{x})$ to spread a local geometric push into a coordinated one-step update, such as shifting neighboring waypoints smoothly along the lane or rescaling depth across a surface.

\subsection{Pre-Execution Trajectory Correction}
\label{subsec:trajttt}

\noindent\textbf{Trajectory head.}
For trajectory correction, $h_{\psi}=\mathcal{F}_{\varphi}$ operates on frozen features $\bb{z}$ in parallel with $\mathcal{F}_0$. On each frame, the head predicts $\bb{S}^0=\mathcal{F}_{\varphi}(\bb{z})$, updates $\varphi\to\varphi'$ by one gradient step on Eq.~\eqref{eq:traj_ssl} with $\bb{c}=(\operatorname{sg}[\hat{\bb{S}}],\operatorname{sg}[\mathcal{P}])$ (stopping gradients into $\mathcal{F}_0$, $\chi$, and $\omega$), and decodes $\bb{S}^*=\mathcal{F}_{\varphi'}(\bb{z})$. By default ($L=0$, Sec.~\ref{subsec:trajttt_exp}), the compact MLP has no forward point fusion: 4D geometry enters only through the gradient step. Optionally ($L\ge 1$), a shared MLP embeds each point's ego coordinates, range, bearing, and normalized step $k/T$; $L$ cross-attention layers fuse $\operatorname{sg}[\mathcal{P}]$ into $\bb{z}$ before readout.

\noindent\textbf{Geometric feedback and task supervision.}
We cover the ego vehicle footprint with $N_{\mathrm{disc}}$ discs of body-frame offsets $\bb{b}_j$ and radii $\rho_j$; at trajectory point $\bb{s}_k$, disc $j$ is centered at $\bb{c}_j(\bb{s}_k)=[x_k,y_k]^\mathsf{T}+\bb{R}(\theta_k)\bb{b}_j$. The conservative metric clearance to an obstacle point set $\bb{P}$,
\begin{equation}
    D(\bb{s}_k,\bb{P})
    =\min_{j}\ \min_{\bb{p}\in\bb{P}}
      \big(\|\bb{p}-\bb{c}_j(\bb{s}_k)\|_2-\rho_j\big),
    \label{eq:minimum_clearance}
\end{equation}
has a closed-form subgradient in $\bb{s}_k$. Let $\bb{s}_k\ominus\bb{s}'_k$ denote the state difference with heading wrapped to $[-\pi,\pi)$. Offline training supervises $\bb{S}^*$ with
\[
    \mathcal{L}^{gt}_{\mathrm{s}}=\frac{1}{T}\sum_{k=1}^{T}\|\bb{W}(\bb{s}_k^*\ominus\bb{s}_k^{gt})\|_1,
\]
where $\bb{W}=\operatorname{diag}(w_x,w_y,w_{\theta})$ normalizes meters and radians. Before execution, with reference-anchoring loss $\ell_{\mathrm{anchor}}=\sum_{k=1}^{T}\|\bb{s}_k\ominus\hat{\bb{s}}_k\|_{\bb{Q}}^2$, the geometric objective combines footprint clearance and time-to-collision:
\begin{equation}
    \begin{aligned}
    \ell_{\mathrm{body}}&=\textstyle\sum_{k=1}^{T}\big[\max\!\big(0,d_{safe}-D(\bb{s}_k,\bb{P}_{k})\big)\big]^2,\\
    \ell_{\mathrm{TTC}}&=\textstyle\sum_{k=1}^{T}\big[\max\!\big(0,\tau_{min}-\operatorname{TTC}_k(\bb{s}_k,\bb{P}_{k})\big)\big]^2,\\
    \mathcal{L}^{ssl}_{\mathrm{s}}&=
    \lambda_{\mathrm{anchor}}\ell_{\mathrm{anchor}}
    +\lambda_{\mathrm{body}}\ell_{\mathrm{body}}
    +\lambda_{\mathrm{TTC}}\ell_{\mathrm{TTC}},
    \end{aligned}
    \label{eq:traj_ssl}
\end{equation}
where $\bb{Q}=\operatorname{diag}(q_x,q_y,q_{\theta})$ weights position and heading residuals to $\hat{\bb{S}}$ to preserve route intent, $\ell_{\mathrm{body}}$ pushes states within margin $d_{safe}$ away from co-temporal points $\bb{P}_{k}$, and $\ell_{\mathrm{TTC}}$ penalizes forward-projected closing times $\operatorname{TTC}_k<\tau_{min}$. Eq.~\eqref{eq:traj_ssl} uses no map-boundary or smoothness rules: road compliance and comfort emerge from offline supervision shaping $\boldsymbol{\Theta}_{\varphi}(\bb{z})$.

\subsection{DepthTTT: 2D-to-3D Metric Lifting}
\label{subsec:depth}

When LiDAR is available, $\bb{P}_0$ is obtained directly by retaining points within an obstacle height band above the road. On camera-only setups, DepthTTT lifts 2D images into 3D metric points without adding external post-processing networks. Pretrained depth foundation models~\citep{depthanythingv2-NeurIPS-2024,depthanything3-arXiv-2025} capture rich scene structure in their backbone features $\Phi(\bb{I})$ but suffer spatially non-uniform scale drift across unseen cameras and domains. DepthTTT freezes the depth backbone $\Phi$ and instantiates Sec.~\ref{subsec:ttt-protocol} directly on the model's final depth prediction layers $h_{\psi}=\mathcal{D}_{\omega}$, updating $\omega\to\omega'$ in one step per frame to decode metric depth $\bb{Z}=\mathcal{D}_{\omega'}(\Phi(\bb{I}))$ with zero added parameters.

\noindent\textbf{Metric temporal feedback.}
With calibrated intrinsics $\bb{K}$ and relative camera pose $[\bb{R},\bb{t}]\in SE(3)$ to a past frame $\bb{I}'$, whose translation $\bb{t}$ carries metric scale from vehicle odometry, a homogeneous pixel $\bb{u}_{i}=[u_i,v_i,1]^\mathsf{T}$ at depth $Z_{i}$ projects to
\begin{equation}
    \bb{u}'_{i}
    =\pi\!\left(\bb{K}\left[
      \bb{R}\big(Z_{i}\bb{K}^{-1}\bb{u}_{i}\big)+\bb{t}\right]\right),
    \label{eq:depth_reprojection}
\end{equation}
where $\pi$ is perspective division. Sampling descriptor maps $\bb{F}_f$ at $\bb{u}'_i$ aligns $\bb{I}'$ with $\bb{I}$ only when $Z_{i}$ matches the metric scale of $\bb{t}$. DepthTTT minimizes the $L_1$ descriptor reprojection loss over valid pixels $\mathcal{V}$,
\begin{equation}
    \mathcal{L}^{ssl}_{\mathrm{d}}
    =\sum_{f\in\{\mathrm{hog},\mathrm{sift}\}}\frac{1}{|\mathcal{V}|}\sum_{i\in\mathcal{V}}
    \big\|\bb{F}_f(\bb{I}')[\bb{u}'_i]-\bb{F}_f(\bb{I})[\bb{u}_i]\big\|_1,
    \label{eq:depth_ssl}
\end{equation}
using illumination-resistant HOG and dense SIFT descriptors so the geometric signal stays stable across lighting and domain shifts; offline supervision $\mathcal{L}^{gt}_{\mathrm{d}}$ is an $L_1$ loss to dense or LiDAR depth. Because one update modifies shared head weights $\omega$ via $\boldsymbol{\Theta}_{\omega}$ rather than independent pixels, metric parallax from static road and background surfaces calibrates scale globally across textureless regions and moving vehicles alike. Back-projecting the adapted multi-camera depth $\bb{Z}$ via extrinsics within the obstacle height band yields $\bb{P}_0=\Pi(\bb{Z})$.

\subsection{PointAhead: 3D-to-4D Temporal Lifting}
\label{subsec:fpe}

Evaluating Eq.~\eqref{eq:traj_ssl} with $\bb{P}_{k}=\bb{P}_0$ across all $k$ freezes moving traffic over a multi-second horizon: oncoming agents enter spaces that appear empty at $t_0$, while a departing lead vehicle leaves ghost obstacles at its $t_0$ position that hold late states back. PointAhead $\mathcal{E}_{\chi}$ completes the 2D--3D--4D chain by aligning 3D history $\{\bb{P}_{-j}\}_{j=0}^{h}$ to the $t_0$ ego frame via odometry, subsampling $N$ persistent point slots per step, and predicting $\mathcal{P}=\{\bb{P}_{k}\}_{k=1}^{T}$ in the same frame so $\bb{s}_k$ and $\bb{P}_{k}$ share both time and coordinates.

\noindent\textbf{Architecture and training.}
Each transformer block factorizes attention into spatial attention across the $N$ slots of one step and causally masked temporal attention across steps of the same slot, cutting per-layer complexity from $T^2N^2$ to $TN^2+NT^2$. Offline training uses causal masking to predict all $T$ horizons in parallel without future leakage, while inference rolls out autoregressively with KV caching. During offline training, ground-truth object poses propagate anchor points to form identity-aligned future targets. We supervise $\mathcal{E}_{\chi}$ with
\begin{equation}
    \mathcal{L}_{\mathrm{pa}}=\mathcal{L}_{xy}
    +\mathcal{L}_{\mathrm{center}}+\mathcal{L}_{\mathrm{yaw}}
    +\tfrac{1}{2}\mathcal{L}_{v}+\tfrac{1}{4}\mathcal{L}_{a}
    +\tfrac{1}{2}\mathcal{L}_{\mathrm{rig}},
    \label{eq:fpe_loss}
\end{equation}
whose terms match corresponding point XY coordinates, object center and heading increments, first- and second-order temporal point differences, and respective object-frame point offsets between predictions and ground truth. All use $L_1$ errors except heading, which uses sine/cosine MSE. Each term is normalized over valid support with motion and horizon weights. Gaussian random-walk pose perturbations during teacher forcing improve rollout robustness. At inference, $\mathcal{E}_{\chi}$ needs no object detections and $\chi$ stays frozen: future observations are unavailable before execution, and training $\mathcal{F}_{\varphi}$ directly on $\mathcal{E}_{\chi}$'s predicted point clouds makes the trajectory update tolerant to forecast noise.

\section{Experiments}
We evaluate overall driving performance, trajectory correction across frozen backbones, and output-space optimization baselines, followed by cross-domain depth adaptation and future obstacle prediction.

\subsection{Experimental Setup}
\label{subsec:setup}

\begin{table*}[ht]
\centering
\caption{State-of-the-art comparison. C/L: camera/LiDAR; SR in \%; Lat.: ms/frame on one B300; --: unavailable.}
\label{tab:sota}
\scriptsize
\setlength{\tabcolsep}{2.2pt}
\begin{subtable}[t]{0.505\textwidth}
\centering
\captionsetup{justification=centering,singlelinecheck=false}
\caption[Bench2Drive validation set.]{Bench2Drive validation set.\\$^\dagger$: DS/SR reproduced by us (DeepSight: \mbox{best-of-2}).}
\label{tab:bench2drive_closed_open}
\begin{tabular}{l c c c c}
\toprule
Method & Mod. & DS & SR & Lat. \\
\midrule
\multicolumn{5}{l}{\textit{End-to-end planners}} \\
UniAD-Base~\pub{2023}~\citep{uniAD-CVPR-2023}   & C    & 45.81 & 16.36 & 174.4 \\
DriveTransformer-L~\pub{2025}~\citep{DriveTransformer-ICLR-2025} & C & 63.46 & 35.01 & 102.5 \\
DiffusionDrive~\pub{2025}~\citep{DiffusionDrive-CVPR-2025,BridgeDrive-ICLR-2026} & C\&L & 77.68 & 52.72 & 14.1 \\
TFv6$^\dagger$~\pub{2026}~\citep{LEAD-CVPR-2026} & C\&L & 95.70 & 87.4 & 122 \\
BridgeDrive$^\dagger$~\pub{2026}~\citep{BridgeDrive-ICLR-2026} & C\&L & 95.83 & 87.9 & 170.7 \\
\midrule
\multicolumn{5}{l}{\textit{VLA models}} \\
ORION~\pub{2025}~\citep{ORION-ICCV-2025} & C    & 77.74 & 54.62 & 166.9 \\
MindDrive-L~\pub{2026}~\citep{MindDrive-ECCV-2026} & C & 80.59 & 58.26 & 209.1 \\
SimLingo$^\dagger$~\pub{2025}~\citep{SimLingo-CVPR-2025} & C & 88.40 & 71.36 & 730 \\
\midrule
\multicolumn{5}{l}{\textit{World action models}} \\
UniDrive-WM~\pub{2026}~\citep{UniDrive-WM-ECCV-2026} & C & 79.31 & 56.42 & 166.9 \\
DeepSight$^\dagger$~\pub{2026}~\citep{DeepSight-ICML-2026} & C   & 87.50 & 69.99 & 2493 \\
OccWAM~\pub{2026}~\citep{OccWAM-arXiv-2026} & C\&L & 90.45 & 77.27 & 26.2 \\
\midrule
ActionTTT~\pub{ours} & C\&L &  \bm{97.07} & \bm{89.6} & 256.2 \\
\bottomrule
\end{tabular}
\end{subtable}\hfill
\begin{subtable}[t]{0.485\textwidth}
\centering
\caption{NAVSIM v1 \texttt{navtest} split. AutoVLA latency uses fast mode.}
\label{tab:navsim}
\setlength{\tabcolsep}{1.5pt}
\begin{tabular}{l c c c c c c c c}
\toprule
Method & Mod. & NC & DAC & TTC & Comf. & EP & PDMS & Lat. \\
\midrule
\multicolumn{9}{l}{\textit{End-to-end planners}} \\
UniAD~\pub{2023}~\citep{uniAD-CVPR-2023} & C    & 97.8 & 91.9 & 92.9 & 100.0 & 78.8 & 83.4 & 174.4  \\
DiffusionDrive~\pub{2025}~\citep{DiffusionDrive-CVPR-2025} & C\&L & 98.2 & 96.2 & 94.7 & 100.0 & 82.2 & 88.1 & 18.0 \\
DrivoR~\pub{2026}~\citep{DrivoR-arXiv-2026} & C    & 99.0 & 98.9 & 96.7 & 100.0 & 90.0 & 93.7 & 31.6 \\
\midrule
\multicolumn{9}{l}{\textit{VLA models}} \\
ORION~\pub{2025}~\citep{ORION-ICCV-2025} & C    & 98.5 & 96.7 & 94.8 & 100.0 & 86.9 & 90.3 & 166.9 \\
AutoVLA~\pub{2025}~\citep{AutoVLA-NeurIPS-2025} & C    & 98.4 & 96.5 & 95.0 & 100.0 & 85.4 & 89.1 & 978.8 \\
Qwen-Drive-1.0-RL~\pub{2026}~\citep{Qwen-Drive-1.0-arXiv-2026} & C    & 98.6 & 98.2 & 95.9 & 100.0 & 84.8 & 90.7 & 940.0 \\
\midrule
\multicolumn{9}{l}{\textit{World action models}} \\
Uni-World VLA~\pub{2026}~\citep{UniWorld-VLA-arXiv-2026} & C    & 98.7 & 96.7 & 96.1 & 100.0 & 83.2 & 89.4 & 492.3 \\
SimWAM-RL~\pub{2026}~\citep{SimWAM-arXiv-2026} & C    & 98.4 & 98.7 & 95.5 & 100.0 & 86.4 & 91.5 & 262.0 \\
\midrule
ActionTTT~\pub{ours} & C    & 98.4 & 99.1 & 94.8 & 100.0 & 93.1 & 94.2 &  169.3 \\
ActionTTT~\pub{ours} & C\&L & \textbf{99.2} & \textbf{99.2} & 95.2 & 99.7 & \textbf{94.0} & \textbf{94.8}  & 76.6 \\
\bottomrule
\end{tabular}
\end{subtable}
\end{table*}

\noindent\textbf{Benchmarks and metrics.} \textbf{NAVSIM}~\citep{navsim-NeurIPS-2024} evaluates eight-pose, 4\,s trajectories in non-reactive simulation, with 103{,}288 \texttt{navtrain} and 12{,}146 \texttt{navtest} frames. We report PDM Score (PDMS), No-at-fault Collision (NC), Drivable Area Compliance (DAC), Time-to-Collision (TTC), Comfort (Comf.), Ego Progress (EP), and Driving Direction Compliance (DDC). \textbf{Bench2Drive}~\citep{Bench2Drive} evaluates Driving Score (DS) and Success Rate (SR) on 220 closed-loop CARLA routes. Training uses 8{,}718 LEAD routes (${\sim}1{,}108{,}190$ frames)~\citep{LEAD-CVPR-2026}. We construct \textbf{Bench2Drive-C30} based on the collision outcomes of three baseline models: SimLingo, BridgeDrive, and DeepSight. We include all 20 routes where at least two baselines collide, plus 10 where only one baseline collides with $c_{\mathrm{coll}}\leq0.5$. Here, $c_{\mathrm{coll}}=0.5^{n_{\mathrm{ped}}}0.6^{n_{\mathrm{veh}}}0.65^{n_{\mathrm{other}}}$, with exponents counting pedestrian, vehicle, and other collisions. We report its mean $\bar{c}_{\mathrm{coll}}$ over all 30 routes (collision-free: 1; higher is better). This subset targets baseline failures, not the full route distribution.

\noindent\textbf{Geometry evaluation.} Depth is evaluated against projected LiDAR at $1080\times1920$ over 0.1--80\,m without scale alignment~\citep{depthanythingv2-NeurIPS-2024}, using AbsRel, SqRel, RMSE$_{\log}$, and $\delta_1$ (error ratio $<1.25$). PointAhead predicts $N=200$ points at $T=8$ steps using 16 transformer layers. Metrics are ADE/FDE and BEV box recall for all, static, and moving ($>1$\,m/s) objects, including moving-object recall at 4\,s (@4s). ActionTTT and DepthTTT each use one fixed-size gradient step, supervise the post-update output during training, and reset adapted weights after every inference frame.

\subsection{Comparison with State of the Art}
\label{subsec:sota}

\noindent\textbf{NAVSIM.} ActionTTT with the DrivoR backbone reaches 94.8 PDMS with camera--LiDAR input and 94.2 with camera-only input, leading the methods in Tab.~\ref{tab:navsim}. Camera-only ActionTTT exceeds DrivoR by 0.5 PDMS, with higher DAC and EP but lower NC and TTC. Depth-derived geometry thus supports competitive driving performance, within 0.6 PDMS of the LiDAR configuration.

\noindent\textbf{Bench2Drive.} On 220 closed-loop routes (Tab.~\ref{tab:bench2drive_closed_open}), ActionTTT with a BridgeDrive backbone achieves 97.07 DS and 89.6\% SR, improving upon our reproduced backbone baseline by 1.24 DS and 1.7 SR percentage points. This extends the strong non-reactive NAVSIM results to driving where executed trajectories affect subsequent observations.

\subsection{How Does ActionTTT Work?}
\label{subsec:trajttt_exp}
\label{subsec:lam_generalization}

\noindent\textbf{Cross-model gains under matched head capacity.}
We train static and ActionTTT 3-layer MLP heads from scratch with identical architecture, parameter count, and schedule on frozen features from planners DiffusionDrive and DrivoR, VLA Qwen-Drive-1.0-RL, and world action model SimWAM-RL (Tab.~\ref{tab:trajttt_head}). Thus, the static DrivoR head differs from the full-schedule, multi-stage decoder in Tab.~\ref{tab:navsim}. This matched-capacity comparison evaluates update-aware training with online correction. Oracle 4D points exclude perception and forecasting errors; Sec.~\ref{subsec:fpe_exp} evaluates predicted geometry.

\begin{table}[t]
\centering
\caption{Matched-capacity heads on NAVSIM \texttt{navtest}, trained for five epochs. ActionTTT uses oracle 4D points. $\Delta$: PDMS gain over the static MLP.}
\label{tab:trajttt_head}
\scriptsize
\setlength{\tabcolsep}{1.1pt}
\resizebox{\linewidth}{!}{%
\begin{tabular}{l l c c c c c c c c}\toprule
Reference & Head & NC & DAC & DDC & TTC & EP & Comf. & PDMS & $\Delta$ \\
\midrule
\multirow{2}{*}{DiffusionDrive} & MLP       & 98.08 & 96.13 & 97.86 & 93.95 & 82.01 & 99.98 & 87.59 & \\
                                & ActionTTT & \textbf{99.20} & \textbf{99.00} & \textbf{98.43} & \textbf{97.52} & \textbf{86.27} & 99.98 & \textbf{92.56} & $+4.97$ \\
\midrule
\multirow{2}{*}{DrivoR}         & MLP       & 98.21 & 97.52 & 97.30 & 93.37 & 90.54 & 99.98 & 91.65 & \\
                                & ActionTTT & \textbf{99.33} & \textbf{98.46} & \textbf{97.89} & \textbf{96.56} & \textbf{90.66} & 99.98 & \textbf{93.69} & $+2.04$ \\
\midrule
\multirow{2}{*}{Qwen-Drive-1.0-RL} & MLP    & 98.64 & 98.07 & 98.51 & 96.06 & 84.44 & 99.75 & 90.48 & \\
                                & ActionTTT & \textbf{99.23} & \textbf{99.24} & \textbf{98.71} & \textbf{97.75} & \textbf{86.83} & \textbf{99.98} & \textbf{93.01} & $+2.53$ \\
\midrule
\multirow{2}{*}{SimWAM-RL}      & MLP       & 98.29 & 98.44 & 98.33 & 95.79 & 86.67 & 98.47 & 91.27 & \\
                                & ActionTTT & \textbf{99.08} & \textbf{99.07} & \textbf{98.55} & \textbf{97.41} & \textbf{87.31} & \textbf{99.98} & \textbf{92.96} & $+1.69$ \\
\bottomrule
\end{tabular}}
\end{table}

\begin{figure*}[t]
\centering
\includegraphics[height=0.26\textwidth]{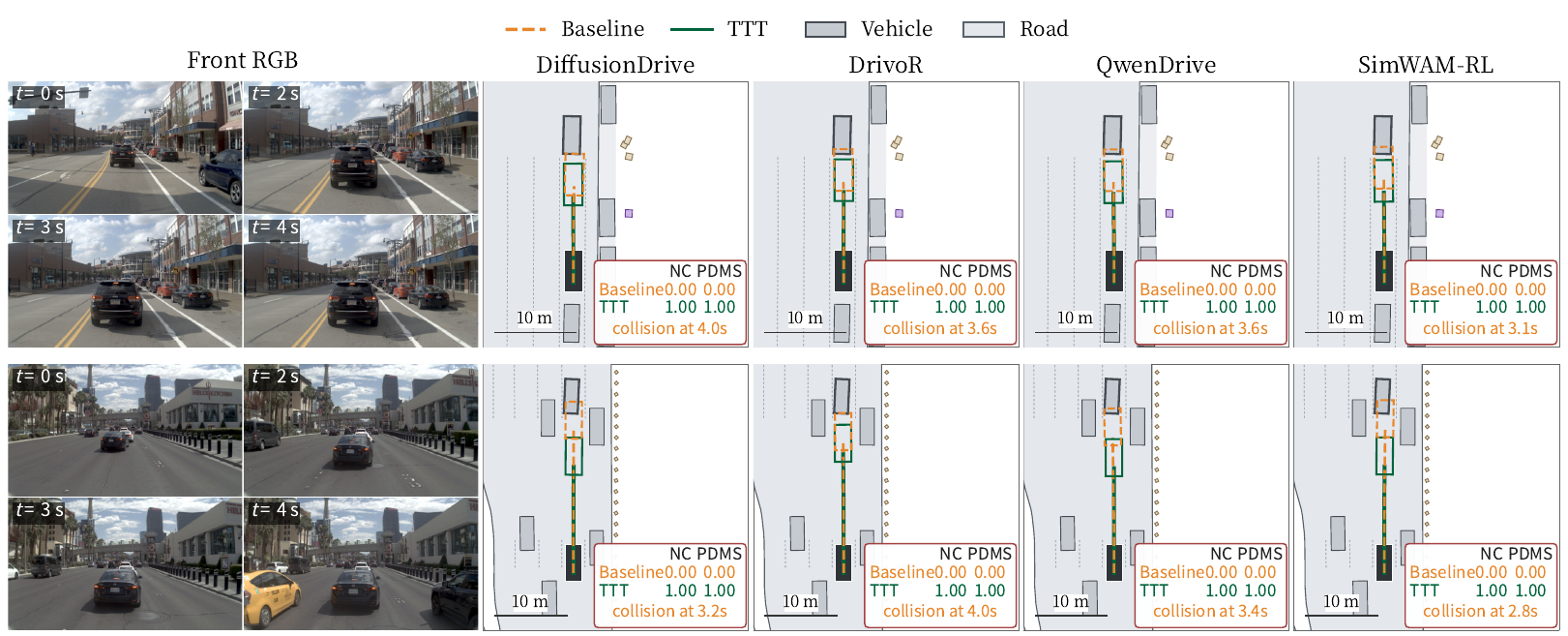}\hfill
\includegraphics[width=0.3404\textwidth,height=0.244\textwidth]{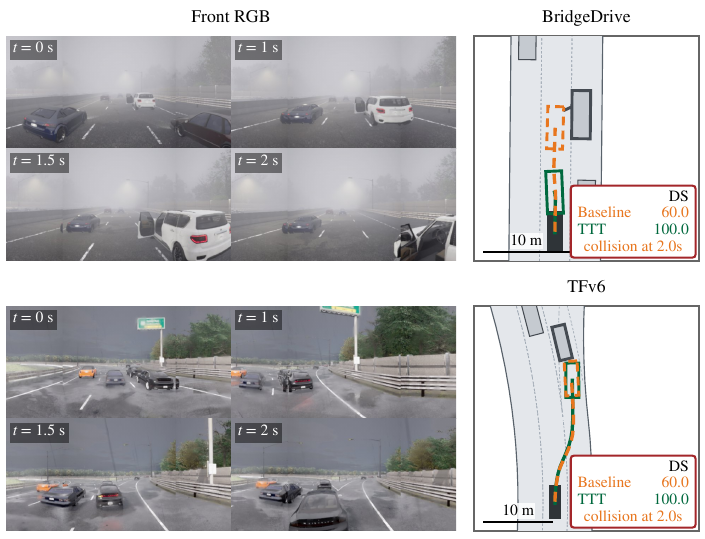}
\caption{Trajectory corrections across driving models on NAVSIM (left) and Bench2Drive (right). Each example pairs front-camera frames with BEV trajectories. Dashed orange: baseline; solid green: ActionTTT. Insets report NC and PDMS on NAVSIM and DS on Bench2Drive; orange annotations mark baseline collision times.}
\label{fig:traj_qual}
\end{figure*}

ActionTTT gains 1.69--4.97 PDMS (2.81 on average), narrowing the range across backbones from 4.06 to 1.13. NC, DAC, and TTC improve alongside EP gains of 0.12--4.26, without reducing Comfort. Safety therefore improves without sacrificing aggregate progress. Fig.~\ref{fig:traj_qual} illustrates the trajectory corrections.

\noindent\textbf{Closed-loop collision reduction on high-risk routes.}
On Bench2Drive-C30 (Sec.~\ref{subsec:setup}), we evaluate whether trajectory corrections reduce collisions in closed-loop driving.

For SimLingo, ActionTTT increases $\bar{c}_{\mathrm{coll}}$ from 0.710 to 0.756, DS from 67.89 to 71.28, and SR from 34.4\% to 40.0\% (Tab.~\ref{tab:trajttt_b2d_collision}), reducing collision penalties while improving route success. BridgeDrive also records higher $\bar{c}_{\mathrm{coll}}$ and DS.

\begin{table}[t]
\centering
\caption{Three-seed CARLA evaluation on Bench2Drive-C30. All entries average three runs per model variant, one per seed. SR in \%; $\bar{c}_{\mathrm{coll}}$: mean collision factor. Ped./Veh./Other count pedestrian, vehicle, and other collisions; Routes counts routes with any collision (out of 30).}
\label{tab:trajttt_b2d_collision}
\scriptsize
\setlength{\tabcolsep}{2.2pt}
\resizebox{\linewidth}{!}{%
\begin{tabular}{l c c c c c c c}
\toprule
 & & & & \multicolumn{3}{c}{Collision counts $\downarrow$} & \\
\cmidrule(lr){5-7}
Reference model & DS$\uparrow$ & SR$\uparrow$ & $\bar{c}_{\mathrm{coll}}\uparrow$ & Ped. & Veh. & Other & Routes$\downarrow$ \\
\midrule
SimLingo & 67.89 & 34.4 & 0.710 & 0.7 & 20.3 & 1.3 & 18.3 \\
ActionTTT (SimLingo) & \textbf{71.28} & \textbf{40.0} & \textbf{0.756} & \textbf{0.0} & \textbf{17.3} & \textbf{0.7} & \textbf{16.0} \\
\midrule
BridgeDrive & 87.56 & 73.3 & 0.904 & 2.3 & 4.7 & 0.0 & 6.3 \\
ActionTTT (BridgeDrive) & \textbf{92.14} & \textbf{81.1} & \textbf{0.943} & \textbf{0.7} & \textbf{3.7} & 0.0 & \textbf{4.0} \\
\bottomrule
\end{tabular}}
\end{table}

\subsection{Weight-Space Update vs.\ Output-Space Optimization}
\label{subsec:traj_where}

\noindent\textbf{Comparison with coordinate-space trajectory optimizers.}
UniAD's Newton collision steps~\citep{uniAD-CVPR-2023} and NeuPAN~\citep{NeuPAN-TRO-2025} refine the static MLP trajectory using the same oracle 4D points as ActionTTT (Tab.~\ref{tab:ttt_where_traj}). UniAD rasterizes these points on a 0.5\,m BEV grid; NeuPAN uses them directly. Obstacle information is matched, while objectives and parameterizations differ. Intr.\ measures scenes with any ego--point overlap, irrespective of fault.

\begin{table}[ht]
\centering
\caption{Weight updates versus output-space optimization with the same oracle points on NAVSIM. $\Delta$: PDMS gain over MLP; Intr.: scenes with ego--point overlap (\%); --: unavailable.}
\label{tab:ttt_where_traj}
\scriptsize
\setlength{\tabcolsep}{1.8pt}
\begin{tabular}{l c c c c c c c c c}
\toprule
Correction & NC & DAC & DDC & TTC & EP & Comf. & PDMS & $\Delta$ & Intr.$\downarrow$ \\
\midrule
\multicolumn{9}{l}{\textit{DiffusionDrive}} \\
None (MLP)                         & 98.08 & 96.13 & 97.86 & 93.95 & 82.01 & 99.98 & 87.59 &          & 6.60 \\
UniAD~\citep{uniAD-CVPR-2023}      & 98.12 & 96.26 & 97.86 & 93.97 & 82.15 & 99.79 & 87.70 & $+0.11$  & 5.17 \\
NeuPAN~\citep{NeuPAN-TRO-2025}     & 98.42 & 95.82 & 97.86 & 94.55 & 82.19 & 99.78 & 87.68 & $+0.09$  & 2.62 \\
ActionTTT                          & \textbf{99.20} & \textbf{99.00} & \textbf{98.43} & \textbf{97.52} & \textbf{86.27} & \textbf{99.98} & \textbf{92.56} & $+4.97$ & \textcolor{red}{--} \\
\midrule
\multicolumn{9}{l}{\textit{DrivoR}} \\
None (MLP)                         & 98.21 & 97.52 & 97.30 & 93.37 & 90.54 & 99.98 & 91.65 &          & 6.76 \\
UniAD~\citep{uniAD-CVPR-2023}      & 98.30 & 97.49 & 97.28 & 93.38 & 90.57 & 99.60 & 91.62 & $-0.03$  & 5.38 \\
NeuPAN~\citep{NeuPAN-TRO-2025}     & 98.55 & 97.39 & 97.10 & 93.88 & \textbf{90.92} & 99.63 & 91.95 & $+0.30$ & 2.75 \\
ActionTTT                          & \textbf{99.33} & \textbf{98.46} & \textbf{97.89} & \textbf{96.56} & 90.66 & \textbf{99.98} & \textbf{93.69} & $+2.04$ & \textcolor{red}{--} \\
\bottomrule
\end{tabular}
\end{table}

Reducing obstacle overlap alone does not ensure better driving. NeuPAN lowers Intr.\ from 6.60\% to 2.62\% on DiffusionDrive and from 6.76\% to 2.75\% on DrivoR, but improves PDMS by only 0.09 and 0.30 points, accompanied by lower DAC and Comfort. UniAD produces smaller changes in both overlap and PDMS. ActionTTT instead gains 4.97 and 2.04 PDMS, raises DAC by 2.87 and 0.94 points, and preserves 99.98 Comfort. NeuPAN achieves slightly higher EP on DrivoR (90.92 vs.\ 90.66), but ActionTTT provides the stronger overall result. This pattern is consistent with expert supervision shaping the learned correction kernel (Eq.~\eqref{eq:ttt_output_step}) to retain road-compliant behavior rather than merely reduce local overlap.

\begin{figure*}[t]
\centering
\begin{minipage}[t]{0.495\textwidth}
\centering
\includegraphics[width=\linewidth]{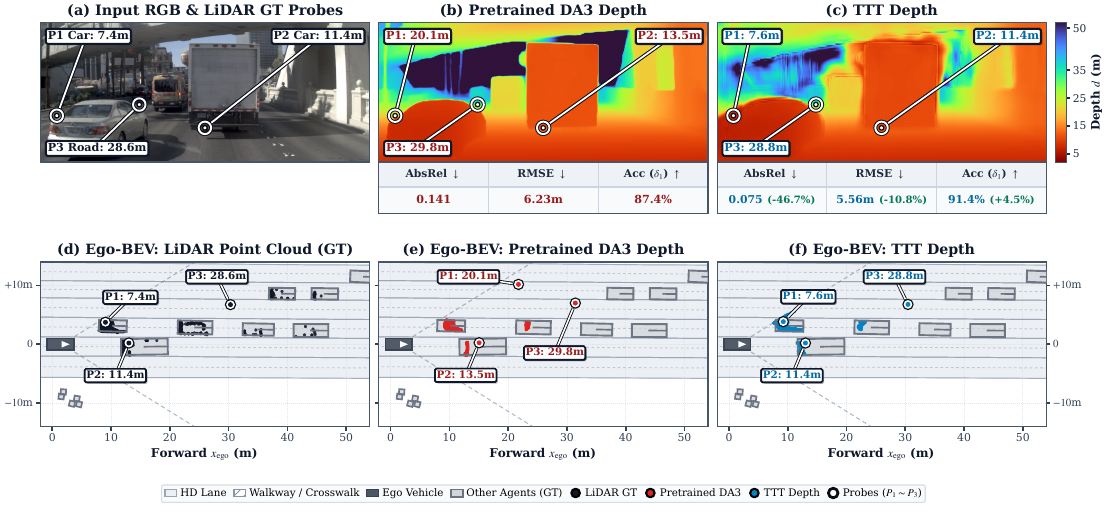}
\end{minipage}\hfill
\begin{minipage}[t]{0.495\textwidth}
\centering
\includegraphics[width=\linewidth]{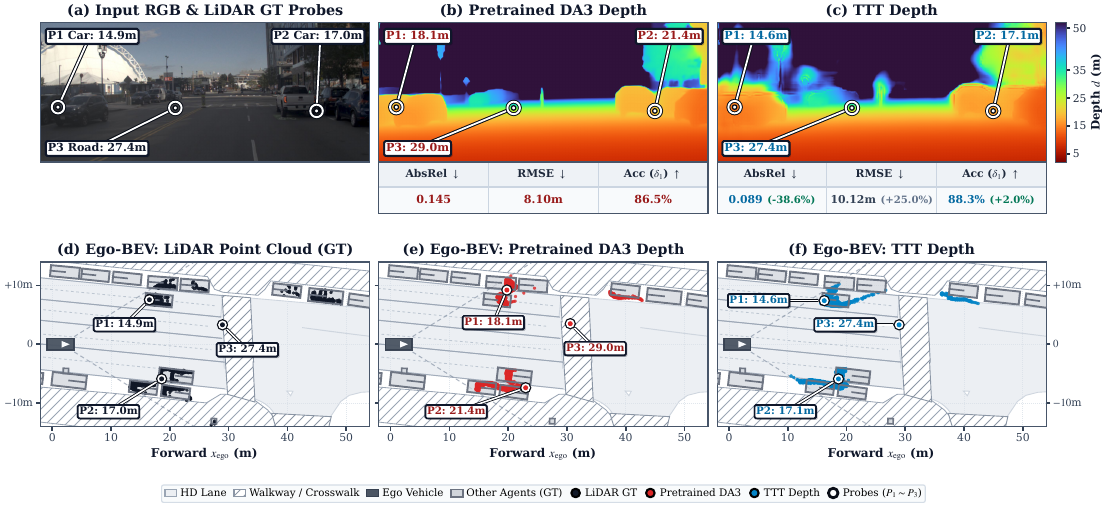}
\end{minipage}
\caption{Metric depth on two NAVSIM scenes. (a) Image with LiDAR depth probes P1--P3. (b), (c) Frozen DA3 and DepthTTT (DA3 + TTT), with AbsRel, RMSE, and $\delta_1$. (d)--(f) LiDAR and back-projected depth points in BEV.}
\label{fig:depth_qual}
\end{figure*}

\subsection{2D-to-3D Metric Lifting for Camera-Only Driving}
\label{subsec:depth_exp}
Starting from pretrained ZoeDepth-NK~\citep{zoedepth-arxiv-2023}, UniDepth v2~\citep{unidepthv2}, and DA2 Metric~\citep{depthanythingv2-NeurIPS-2024}, we train on 2{,}048 synthetic Bench2Drive frames only and test on real NAVSIM and held-out Town 13. A direct fine-tuning baseline uses the same frames, trainable parameters, and schedule with sparse LiDAR supervision but no online update, separating the effect of the DepthTTT step from that of synthetic training (Tab.~\ref{tab:depth_sim2real}).

\begin{table}[t]
\centering
\caption{Sim-to-real depth on real NAVSIM \texttt{navtest} (12{,}146 images) and held-out synthetic Town 13 (612 frames). All variants train only on synthetic Bench2Drive frames; finetuned: same data and schedule without the online update. $\delta_1$ in \%; bold: best per model.}
\label{tab:depth_sim2real}
\scriptsize
\setlength{\tabcolsep}{2.4pt}
\begin{tabular}{l c c c c c}
\toprule
 & \multicolumn{4}{c}{NAVSIM \texttt{navtest} (real)} & Town 13 \\
\cmidrule(lr){2-5}\cmidrule(lr){6-6}
Method & AbsRel$\downarrow$ & SqRel$\downarrow$ & RMSE$_{\log}\downarrow$ & $\delta_1\uparrow$ & AbsRel$\downarrow$ \\
\midrule
ZoeDepth-NK~\citep{zoedepth-arxiv-2023} & 0.3110 & 2.604 & 0.322 & 39.87 & 0.5134 \\
\quad finetuned & 0.2112 & 2.182 & 0.320 & 62.65 & 0.2405 \\
\quad + DepthTTT  & \textbf{0.2018} & \textbf{2.145} & \textbf{0.308} & \textbf{67.27} & \textbf{0.2374} \\
\midrule
UniDepth v2~\citep{unidepthv2} & 0.1404 & 2.499 & 0.238 & 88.79 & 0.1932 \\
\quad finetuned & 0.1165 & \textbf{1.538} & 0.217 & 88.84 & 0.1184 \\
\quad + DepthTTT & \textbf{0.1155} & 1.589 & \textbf{0.216} & \textbf{88.90} & \textbf{0.1167} \\
\midrule
DA2 Metric~\citep{depthanythingv2-NeurIPS-2024} & 0.3106 & 3.272 & 0.313 & 52.61 & 0.5078 \\
\quad finetuned & 0.2108 & 2.090 & 0.296 & 68.60 & \textbf{0.1342} \\
\quad + DepthTTT & \textbf{0.2064} & \textbf{2.030} & \textbf{0.292} & \textbf{69.49} & 0.1377 \\
\bottomrule
\end{tabular}
\end{table}
 
Synthetic fine-tuning alone lowers NAVSIM AbsRel from 0.3110 to 0.2112 for ZoeDepth-NK, from 0.1404 to 0.1165 for UniDepth v2, and from 0.3106 to 0.2108 for DA2 Metric. DepthTTT lowers it further to 0.2018, 0.1155, and 0.2064 and raises $\delta_1$ on all three models, most for ZoeDepth-NK (62.65\% to 67.27\%). On ZoeDepth-NK and DA2 Metric, DepthTTT also improves every NAVSIM metric over direct fine-tuning. The gain is not uniform: UniDepth v2 has a higher SqRel than its finetuned counterpart (1.589 vs.\ 1.538), and DA2 Metric a slightly higher Town 13 AbsRel (0.1377 vs.\ 0.1342).

Relative to the original models, DepthTTT reduces real-world AbsRel by 35.1\%, 17.7\%, and 33.5\%. Because both variants see the same labeled frames, the gap to direct fine-tuning comes from update-aware training and the online step rather than extra supervision. These results show a benefit at the depth-module level, not zero-shot transfer of the full driving system. Fig.~\ref{fig:depth_qual} shows complementary DA3 examples; Sec.~\ref{subsec:fpe_exp} evaluates depth-derived obstacle points.

\subsection{3D-to-4D Lifting and Ghost-Obstacle Release}
\label{subsec:fpe_exp}
\label{subsec:fpp_arch}
\label{subsec:fpp_rollout}

\begin{figure}[t]
\centering
\includegraphics[width=\linewidth]{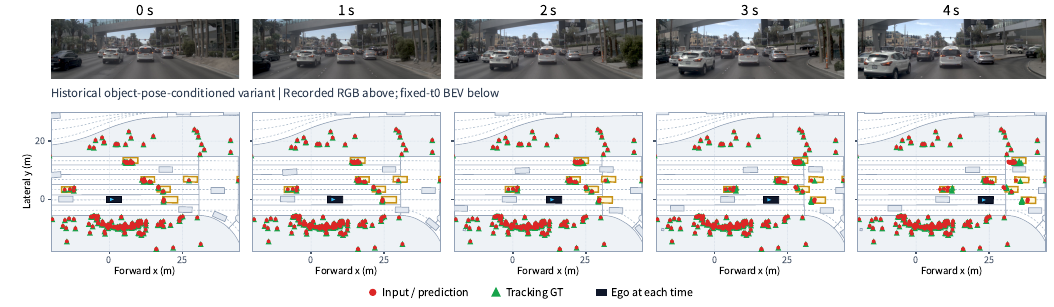}
\caption{Temporal BEV prediction on NAVSIM.}
\label{fig:pointahead_temporal}
\end{figure}

\noindent\textbf{Releasing ghost obstacles of static $t_0$ scans.}
Tab.~\ref{tab:fpe_need} compares sensed and predicted points supplied to $\mathcal{L}^{ssl}_{\mathrm{s}}$, averaged over the four reference models in Tab.~\ref{tab:trajttt_head}. Static variants repeat current LiDAR or DepthTTT points over eight future steps ($\bb{P}_{k}=\bb{P}_0$); PointAhead predicts a time-indexed field, with future ground-truth points as the oracle. Fig.~\ref{fig:pointahead_temporal} shows temporal BEV predictions on NAVSIM.

\begin{table}[t]
\centering
\caption{Obstacle feedback on NAVSIM, averaged over the four backbones. $\Delta$: PDMS gain over static MLP; bold: best non-oracle result.}
\label{tab:fpe_need}
\scriptsize
\setlength{\tabcolsep}{1.6pt}
\begin{tabular}{l c c c c c c c c}
\toprule
Points & NC & DAC & DDC & TTC & EP & Comf. & PDMS & $\Delta$ \\
\midrule
None (static MLP)        & 98.30 & 97.54 & 98.00 & 94.79 & 85.92 & 99.55 & 90.25 & \\
\midrule
$t_0$ LiDAR              & \textbf{99.22} & \textbf{98.99} & \textbf{98.41} & 97.33 & 86.95 & \textbf{99.98} & 92.75 & $+2.51$ \\
$t_0$ DepthTTT           & 99.19 & 98.91 & 98.39 & 97.28 & 86.75 & \textbf{99.98} & 92.61 & $+2.36$ \\
\midrule
LiDAR + PointAhead       & 99.14 & 98.95 & \textbf{98.41} & 97.27 & \textbf{87.72} & \textbf{99.98} & \textbf{93.01} & $\mathbf{+2.77}$ \\
DepthTTT + PointAhead    & 99.15 & 98.94 & 98.36 & \textbf{97.36} & 87.43 & \textbf{99.98} & 92.93 & $+2.68$ \\
\midrule
$t_0$--$t_4$ GT (oracle) & 99.21 & 98.94 & 98.40 & 97.31 & 87.77 & 99.98 & 93.05 & $+2.81$ \\
\bottomrule
\end{tabular}
\end{table}

Current-frame points recover much of the gain over the static MLP: PDMS reaches 92.75 with LiDAR and 92.61 with DepthTTT, compared with 90.25 without geometric correction. PointAhead raises these scores to 93.01 and 92.93, within 0.04 and 0.12 of the 93.05 oracle result. Thus, predicted geometry approaches the oracle's aggregate performance, with depth-derived points remaining competitive with LiDAR.

The clearest benefit of temporal prediction is higher progress rather than higher NC. EP increases from 86.95 to 87.72 for LiDAR and from 86.75 to 87.43 for DepthTTT, while NC decreases slightly. This pattern is consistent with reduced conservatism: repeating $t_0$ points keeps a departing vehicle's previous location occupied, whereas time-indexed predictions can release that space for later trajectory states. Predicted-point NC and TTC remain within 0.07 of the oracle for both inputs.

\noindent\textbf{Predictor training and attention factorization.}
On Bench2Drive (Tab.~\ref{tab:fpp_attn}), causal-masked training improves every prediction metric over autoregressive training, including moving-object recall (65.02\% to 68.04\%) and ADE (0.117 to 0.091\,m). Training time falls from 68.10 to 34.98 hours, with identical KV-cached inference. Factorized attention reduces attention entries by $7.7\times$, training time to 19.00 hours, and inference compute to 59.40 GFLOPS. Moving-object recall at 4\,s improves from 54.27\% to 58.04\%, although ADE/FDE increase slightly from 0.091/0.175 to 0.094/0.181\,m. The design trades a small increase in point displacement error for better object coverage and lower computational cost.

\begin{table}[t]
\centering
\caption{PointAhead on Bench2Drive. GFLOPS: KV-cached inference; Train: hours for 45{,}500 updates; recall in \%, ADE/FDE in meters.}
\label{tab:fpp_attn}
\scriptsize
\setlength{\tabcolsep}{2.2pt}
\begin{tabular}{l c c c c c c c c}
\toprule
Variant & GFLOPS$\downarrow$ & Train$\downarrow$ & Dyn.$\uparrow$ & Stat.$\uparrow$ & All$\uparrow$ & @4s$\uparrow$ & ADE$\downarrow$ & FDE$\downarrow$ \\
\midrule
\multicolumn{9}{l}{\textit{Training scheme}} \\
Autoregressive & \textbf{64.21} & 68.10 & 65.02 & 91.37 & 80.38 & 53.42 & 0.117 & 0.206 \\
Causal masking & \textbf{64.21} & \textbf{34.98} & \textbf{68.04} & \textbf{96.97} & \textbf{84.90} & \textbf{54.27} & \textbf{0.091} & \textbf{0.175} \\
\midrule
\multicolumn{9}{l}{\textit{Attention}} \\
Joint & 64.21 & 34.98 & 68.04 & 96.97 & 84.90 & 54.27 & \textbf{0.091} & \textbf{0.175} \\
Factorized & \textbf{59.40} & \textbf{19.00} & \textbf{69.26} & \textbf{97.27} & \textbf{85.57} & \textbf{58.04} & 0.094 & 0.181 \\
\bottomrule
\end{tabular}
\end{table}

\section{Conclusion}

We introduced ActionTTT, a physical test-time training framework with a lightweight
trajectory head on a frozen pretrained action model, its original decoder as the
reference anchor, and one pre-execution weight update driven by metric geometric
feedback. With DepthTTT's 2D-to-3D camera metric lifting and PointAhead's 3D-to-4D
obstacle forecasting, it converts clearance conflicts into scene-consistent
trajectory adjustments without updating the backbone.
Across frozen reference models from three action-model families, ActionTTT
reaches 94.8 PDMS on NAVSIM, improves static heads of the same architecture by
1.69 to 4.97 PDMS while retaining 98.5\% of the oracle gain with predicted 4D
obstacle fields, and reduces closed-loop collisions on Bench2Drive. Future work
will extend pre-execution geometric updates to interactive multi-agent rollouts
and onboard edge deployment.



{
    \small
    \bibliographystyle{ieeenat_fullname}
    \bibliography{references/paper,references/related-work}

@article{QuadrifocalDDVO-IJRR-2010,
  title={Real-time quadrifocal visual odometry},
  author={Comport, Andrew I and Malis, Ezio and Rives, Patrick},
  journal={The International Journal of Robotics Research},
  volume={29},
  number={2-3},
  pages={245--266},
  year={2010},
  publisher={SAGE Publications Sage UK: London, England}
}

@article{DSO-TPAMI-2018,
  title   = {Direct Sparse Odometry},
  author  = {Engel, Jakob and Koltun, Vladlen and Cremers, Daniel},
  journal = {IEEE Transactions on Pattern Analysis and Machine Intelligence},
  volume  = {40},
  number  = {3},
  pages   = {611--625},
  year    = {2018}
}

@inproceedings{LSDSLAM-ECCV-2014,
  title     = {{LSD-SLAM}: Large-Scale Direct Monocular {SLAM}},
  author    = {Engel, Jakob and Sch{\"o}ps, Thomas and Cremers, Daniel},
  booktitle = {ECCV},
  pages     = {834--849},
  year      = {2014}
}

@inproceedings{MAML-ICML-2017,
  title     = {Model-Agnostic Meta-Learning for Fast Adaptation of Deep Networks},
  author    = {Finn, Chelsea and Abbeel, Pieter and Levine, Sergey},
  booktitle = {ICML},
  pages     = {1126--1135},
  year      = {2017}
}

@book{GaussianNewton-2008,
  title     = {Encyclopedia of optimization},
  author    = {Floudas, Christodoulos A and Pardalos, Panos M},
  year      = {2008},
  publisher = {Springer Science \& Business Media}
}

@inproceedings{ICFCESM-IROS-2013,
  title        = {Efficient compositional approaches for real-time robust direct visual odometry from RGB-D data},
  author       = {Klose, Sebastian and Heise, Philipp and Knoll, Alois},
  booktitle    = {IROS},
  pages        = {1100--1106},
  year         = {2013},
address={Tokyo, Japan}
}

@inproceedings{ESM-ICRA-2004,
  title={Improving vision-based control using efficient second-order minimization techniques},
  author={Malis, Ezio},
  booktitle={ICRA},
  volume={2},
  pages={1843--1848},
  year={2004},
  organization={IEEE}
}

@inproceedings{genAD-ECCV-2024,
  title={Genad: Generative end-to-end autonomous driving},
  author={Zheng, Wenzhao and Song, Ruiqi and Guo, Xianda and Zhang, Chenming and Chen, Long},
  booktitle={ECCV},
  pages={87--104},
  year={2024},
  organization={Springer}
}

@inproceedings{VAD-ICCV-2023,
  title={Vad: Vectorized scene representation for efficient autonomous driving},
  author={Jiang, Bo and Chen, Shaoyu and Xu, Qing and Liao, Bencheng and Chen, Jiajie and Zhou, Helong and Zhang, Qian and Liu, Wenyu and Huang, Chang and Wang, Xinggang},
  booktitle={ICCV},
  pages={8340--8350},
  year={2023}
}

@inproceedings{impromptuVLA-NIPS-2025,
  title={Impromptu VLA: Open Weights and Open Data for Driving Vision-Language-Action Models},
  author={Chi, Haohan and Gao, Huan-ang and Liu, Ziming and Liu, Jianing and Liu, Chenyu and Li, Jinwei and Yang, Kaisen and Yu, Yangcheng and Wang, Zeda and Li, Wenyi and others},
  booktitle={NeuIPS},
  year={2025}
}

@article{RT-2-CoRL-2023,
  author  = {Brianna Zitkovich and Tianhe Yu and Sichun Xu and Peng Xu and
             Ted Xiao and Fei Xia and Jialin Wu and Paul Wohlhart and
             Stefan Welker and Ayzaan Wahid and Quan Vuong and
             Vincent Vanhoucke and Huong Tran and Radu Soricut and
             Anikait Singh and Jaspiar Singh and Pierre Sermanet and
             Pannag R. Sanketi and Grecia Salazar and Michael S. Ryoo and
             Krista Reymann and Kanishka Rao and Karl Pertsch and Igor Mordatch and
             Henryk Michalewski and Yao Lu and Sergey Levine and Lisa Lee and
             Tsang-Wei Edward Lee and Isabel Leal and Yuheng Kuang and Dmitry Kalashnikov and
             Ryan Julian and Nikhil J. Joshi and Alex Irpan and Brian Ichter and
             Jasmine Hsu and Alexander Herzog and Karol Hausman and
             Keerthana Gopalakrishnan and Chuyuan Fu and Pete Florence and
             Chelsea Finn and Kumar Avinava Dubey and Danny Driess and
             Krzysztof Marcin Choromanski and Xi Chen and Yevgen Chebotar and
             Justice Carbajal and Noah Brown and Anthony Brohan and
             Montserrat Gonzalez Arenas and Kehang Han},
  title   = {{RT-2}: {Vision–Language–Action} Models Transfer Web Knowledge to Robotic Control},
  journal = {CoRL},  
  volume  = {229},
  pages   = {2165--2183},       
  year    = {2023}
}

@article{OpenVLA-CoRL-2025,
  author  = {Kim, Moo Jin and Pertsch, Karl and Karamcheti, Siddharth and Xiao, Ted and Balakrishna, Ashwin and Nair, Suraj and Rafailov, Rafael and Foster, Ethan P. and Sanketi, Pannag R. and Vuong, Quan and Kollar, Thomas and Burchfiel, Benjamin and Tedrake, Russ and Sadigh, Dorsa and Levine, Sergey and Liang, Percy and Finn, Chelsea},
  title   = {{OpenVLA}: An Open-Source {Vision-Language-Action} Model},
  journal = {CoRL},  
  volume  = {270},
  pages   = {2679--2713},
  year    = {2025}
}

@article{DINOv2-TMLR-2024,
  author  = {Oquab, Maxime and Darcet, Timoth{\'e}e and Moutakanni, Th{\'e}o and Vo, Huy V. and Szafraniec, Marc and Khalidov, Vasil and Fernandez, Pierre and Haziza, Daniel and Massa, Francisco and El{-}Nouby, Alaaeldin and Assran, Mahmoud and Ballas, Nicolas and Galuba, Wojciech and Howes, Russell and Huang, Po{-}Yao and Li, Shang{-}Wen and Misra, Ishan and Rabbat, Michael and Sharma, Vasu and Synnaeve, Gabriel and Xu, Hu and Jegou, Herve and Mairal, Julien and Labatut, Patrick and Joulin, Armand and Bojanowski, Piotr},
  title   = {{DINOv2}: Learning Robust Visual Features without Supervision},
  journal = {Trans. Mach. Learn. Res. (TMLR)},
  volume  = {2024},
  year    = {2024}
}

@article{BLIP-2-ICML-2023,
  author    = {Li, Junnan and Li, Dongxu and Savarese, Silvio and Hoi, Steven},
  title     = {{BLIP-2}: Bootstrapping Language-Image Pre-training with Frozen Image Encoders and Large Language Models},
  journal = {ICML},
  year      = {2023},
  volume    = {202},
  pages     = {19730--19742}
}

@inproceedings{ORION-ICCV-2025,
  author    = {Fu, Haoyu and Zhang, Diankun and Zhao, Zongchuang and Cui, Jianfeng and Liang, Dingkang and Zhang, Chong and Zhang, Dingyuan and Xie, Hongwei and Wang, Bing and Bai, Xiang},
  title     = {{ORION}: A Holistic End-to-End Autonomous Driving Framework by Vision-Language Instructed Action Generation},
  booktitle = {Proceedings of the IEEE/CVF International Conference on Computer Vision (ICCV)},
  year      = {2025}
}

@article{SimWAM-arXiv-2026,
  author  = {Zhao, Zongchuang and Zhou, Xin and Xu, Tianyang and Sun, Zhengyang and Zhou, Kaixuan and Li, Honglin and Liang, Dingkang and Bai, Xiang},
  title   = {{SimWAM}: A Simple World Action Model for End-to-End Autonomous Driving},
  journal = {arXiv preprint arXiv:2608.07468},
  year    = {2026},
  url     = {https://arxiv.org/abs/2608.07468}
}

@inproceedings{LEAD-CVPR-2026,
  author    = {Nguyen, Long and Fauth, Micha and Jaeger, Bernhard and Dauner, Daniel and Igl, Maximilian and Geiger, Andreas and Chitta, Kashyap},
  title     = {{LEAD}: Minimizing Learner-Expert Asymmetry in End-to-End Driving},
  booktitle = {Proceedings of the IEEE/CVF Conference on Computer Vision and Pattern Recognition (CVPR)},
  year      = {2026}
}

@inproceedings{DriveTransformer-ICLR-2025,
  author    = {Jia, Xiaosong and You, Junqi and Zhang, Zhiyuan and Yan, Junchi},
  title     = {{DriveTransformer}: Unified Transformer for Scalable End-to-End Autonomous Driving},
  booktitle = {International Conference on Learning Representations (ICLR)},
  year      = {2025},
  url       = {https://arxiv.org/abs/2503.07656}
}

@inproceedings{MindDrive-ECCV-2026,
  author    = {Fu, Haoyu and Zhang, Diankun and Zhao, Zongchuang and Cui, Jianfeng and Xie, Hongwei and Wang, Bing and Chen, Guang and Ye, Hangjun and Liang, Dingkang and Bai, Xiang},
  title     = {{MindDrive}: A Vision-Language-Action Model for Autonomous Driving via Online Reinforcement Learning},
  booktitle = {Proceedings of the European Conference on Computer Vision (ECCV)},
  year      = {2026},
  url       = {https://arxiv.org/abs/2512.13636}
}

@inproceedings{BridgeDrive-ICLR-2026,
  author    = {Liu, Shu and Chen, Wenlin and Li, Weihao and Wang, Zheng and Yang, Lijin and Huang, Jianing and Zhang, Yipin and Huang, Zhongzhan and Cheng, Ze and Yang, Hao},
  title     = {{BridgeDrive}: Diffusion Bridge Policy for Closed-Loop Trajectory Planning in Autonomous Driving},
  booktitle = {International Conference on Learning Representations (ICLR)},
  year      = {2026},
  url       = {https://arxiv.org/abs/2509.23589}
}

@inproceedings{UniDrive-WM-ECCV-2026,
  author    = {Xiong, Zhexiao and Ye, Xin and Yaman, Burhan and Cheng, Sheng and Lu, Yiren and Luo, Jingru and Jacobs, Nathan and Ren, Liu},
  title     = {{UniDrive-WM}: Unified Understanding, Planning and Generation World Model for Autonomous Driving},
  booktitle = {Proceedings of the European Conference on Computer Vision (ECCV)},
  year      = {2026},
  url       = {https://arxiv.org/abs/2601.04453}
}

@inproceedings{DeepSight-ICML-2026,
  author    = {Zhang, Lingjun and Wu, Changjie and Shi, Linzhe and Li, Jiangyang and Liu, Jiaxin and Yang, Lei and Zhang, Hang and Xu, Mu and Wang, Hong},
  title     = {{DeepSight}: Long-Horizon World Modeling via Latent States Prediction for End-to-End Autonomous Driving},
  booktitle = {Proceedings of the International Conference on Machine Learning (ICML)},
  year      = {2026},
  url       = {https://arxiv.org/abs/2605.10564}
}

@article{OccWAM-arXiv-2026,
  author  = {Huang, Qihang and Huang, Wenhui and Chua, Collister and Fang, Shiyu and Chen, Zhan and Zhang, Songyan and Wang, Zhidong and Tian, Daiying and Lv, Chen},
  title   = {{OccWAM}: Occupancy World-Action Models with Joint Scene-to-Ego Flow Matching},
  journal = {arXiv preprint arXiv:2610.17688},
  year    = {2026},
  url     = {https://arxiv.org/abs/2610.17688}
}

@article{DrivoR-arXiv-2026,
  author  = {Kirby, Ellington and Boulch, Alexandre and Xu, Yihong and Yin, Yuan and Puy, Gilles and Zablocki, {\'E}loi and Bursuc, Andrei and Gidaris, Spyros and Marlet, Renaud and Bartoccioni, Florent and Cao, Anh-Quan and Samet, Nermin and Vu, Tuan-Hung and Cord, Matthieu},
  title   = {Driving on Registers},
  journal = {arXiv preprint arXiv:2601.05083},
  year    = {2026},
  url     = {https://arxiv.org/abs/2601.05083}
}

@article{Qwen-Drive-1.0-arXiv-2026,
  author  = {Zhou, Xin and Zhao, Zongchuang and Yang, Zhibo and Li, Mingsheng and Zhong, Humen and Bai, Shuai and Chu, Du and Chen, Ruizhe and Li, Zhaohai and Tang, Jun and Wang, Qiuyue and Yang, Mingkun and Zhang, Jiazhao and Liu, Dayiheng and Liang, Dingkang and Bai, Xiang},
  title   = {{Qwen-Drive-1.0}: An Initial Step towards a Vision-Language Foundation Model for Autonomous Driving},
  journal = {arXiv preprint arXiv:2609.00111},
  year    = {2026},
  url     = {https://arxiv.org/abs/2609.00111}
}

@article{NVILA-CVPR-2025,
  author    = {Liu, Zhijian and Zhu, Ligeng and Shi, Baifeng and Zhang, Zhuoyang and Lou, Yuming and Yang, Shang and Xi, Haocheng and Cao, Shiyi and Gu, Yuxian and Li, Dacheng and Li, Xiuyu and Fang, Yunhao and Chen, Yukang and Hsieh, Cheng-Yu and Huang, De-An and Cheng, An-Chieh and Nath, Vishwesh and Hu, Jinyi and Liu, Sifei and Krishna, Ranjay and Xu, Daguang and Wang, Xiaolong and Molchanov, Pavlo and Kautz, Jan and Yin, Hongxu and Han, Song and Lu, Yao},
  title     = {{NVILA}: Efficient Frontier Visual Language Models},
  journal = {CVPR},
  pages={4122--4134},
  year      = {2025}
}

@article{DriveBench-arXiv-2025,
  author  = {Xie, Shaoyuan and Kong, Lingdong and Dong, Yuhao and Sima, Chonghao and Zhang, Wenwei and Chen, Qi Alfred and Liu, Ziwei and Pan, Liang},
  title   = {Are {VLMs} Ready for Autonomous Driving? An Empirical Study from the Reliability, Data, and Metric Perspectives},
  journal = {arXiv preprint arXiv:2501.04003},
  year    = {2025}
}

@article{MAPLM-CVPR-2024,
  author  = {Cao, Xu and Zhou, Tong and Ma, Yunsheng and Ye, Wenqian and Cui, Can and Tang, Kun and Cao, Zhipeng and Liang, Kaizhao and Wang, Ziran and Rehg, James M. and Zheng, Chao},
  title   = {{MAPLM}: A Real-World Large-Scale {Vision-Language} Benchmark for Map and Traffic Scene Understanding},
  journal = {CVPR},
  pages   = {21819--21830},
  year    = {2024}
}

@article{NuScenes-SpatialQA-arXiv-2025,
  author  = {Tian, Kexin and Mao, Jingrui and Zhang, Yunlong and Jiang, Jiwan and Zhou, Yang and Tu, Zhengzhong},
  title   = {{NuScenes-SpatialQA}: A Spatial Understanding and Reasoning Benchmark for {Vision-Language} Models in Autonomous Driving},
  journal = {arXiv preprint arXiv:2504.03164},
  year    = {2025}
}

@article{SimLingo-CVPR-2025,
  author  = {Renz, Katrin and Chen, Long and Arani, Elahe and Sinavski, Oleg},
  title   = {SimLingo: Vision-Only Closed-Loop Autonomous Driving with Language-Action Alignment},
  journal = {CVPR},
  pages   = {11993-12003},
  year    = {2025}
}

@article{OpenDriveVLA-arXiv-2025,
  author  = {Zhou, Xingcheng and Han, Xuyuan and Yang, Feng and Ma, Yunpu and Knoll, Alois C.},
  title   = {{OpenDriveVLA}: Towards End-to-end Autonomous Driving with Large {Vision Language Action} Model},
  journal = {arXiv preprint arXiv:2503.23463},
  year    = {2025}
}

@article{DriveGPT4-V2-CVPR-2025,
  author  = {Xu, Zhenhua and Bai, Yan and Zhang, Yujia and Li, Zhuoling and Xia, Fei and Wong, Kwan-Yee K. and Wang, Jianqiang and Zhao, Hengshuang},
  title   = {{DriveGPT4-V2}: Harnessing Large Language Model Capabilities for Enhanced Closed-Loop Autonomous Driving},
  journal = {CVPR},
  pages   = {17261--17270},
  year    = {2025}
}

@article{IRL-VLA-arXiv-2025,
  author  = {Jiang, Anqing and Gao, Yu and Wang, Yiru and Sun, Zhigang and Wang, Shuo and Heng, Yuwen and Sun, Hao and Tang, Shichen and Zhu, Lijuan and Chai, Jinhao and Wang, Jijun and Gu, Zichong and Jiang, Hao and Sun, Li},
  title   = {{IRL-VLA}: Training an {Vision-Language-Action} Policy via Reward World Model},
  journal = {arXiv preprint arXiv:2508.06571},
  year    = {2025}
}

@article{NeuPAN-TRO-2025,
  author  = {Han, Ruihua and Wang, Shuai and Wang, Shuaijun and Zhang, Zeqing and Chen, Jianjun and Lin, Shijie and Li, Chengyang and Xu, Chengzhong and Eldar, Yonina C. and Hao, Qi and Pan, Jia},
  title   = {{NeuPAN}: Direct Point Robot Navigation With End-to-End Model-Based Learning},
  journal = {IEEE TRO},
  volume  = {41},
  pages   = {2804--2824},
  year    = {2025}
}

@article{LanguageMPC-arXiv-2025,
  author  = {Sha, Hao and Mu, Yao and Jiang, Yuxuan and Chen, Li and Xu, Chenfeng and Luo, Ping and Li, Shengbo Eben and Tomizuka, Masayoshi and Zhan, Wei and Ding, Mingyu},
  title   = {{LanguageMPC}: Large Language Models as Decision Makers for Autonomous Driving},
  journal = {arXiv preprint arXiv:2310.03026},
  year    = {2025}
}

@article{VLM-MPC-arXiv-2024,
  author  = {Long, Keke and Shi, Haotian and Liu, Jiaxi and Li, Xiaopeng},
  title   = {VLM-MPC: Vision Language Foundation Model (VLM)-Guided Model Predictive Controller (MPC) for Autonomous Driving},
  journal = {arXiv preprint arXiv:2408.04821},
  year    = {2024}
}

@article{OnboardLLM-RSS-2025,
  author  = {Baumann, Nicolas and Hu, Cheng and Sivasothilingam, Paviththiren and Qin, Haotong and Xie, Lei and Magno, Michele and Benini, Luca},
  title   = {Enhancing Autonomous Driving Systems with On-Board Deployed Large Language Models},
  journal = {RSS},
  year    = {2025}
}

@article{LLaVA-3D-arXiv-2025,
  author  = {Zhu, Chenming and Wang, Tai and Zhang, Wenwei and Pang, Jiangmiao and Liu, Xihui},
  title   = {{LLaVA-3D}: A Simple yet Effective Pathway to Empowering {LMMs} with 3D-awareness},
  journal = {arXiv preprint arXiv:2409.18125},
  year    = {2025}
}

@article{GeoVLA-arXiv-2025,
  author  = {Sun, Lin and Xie, Bin and Liu, Yingfei and Shi, Hao and Wang, Tiancai and Cao, Jiale},
  title   = {{GeoVLA}: Empowering 3D Representations in {Vision-Language-Action} Models},
  journal = {arXiv preprint arXiv:2508.09071},
  year    = {2025}
}

@article{SpatialVLA-RSS-2025,
  author  = {Qu, Delin and Song, Haoming and Chen, Qizhi and Yao, Yuanqi and Ye, Xinyi and Ding, Yan and Wang, Zhigang and Gu, JiaYuan and Zhao, Bin and Wang, Dong and Li, Xuelong},
  title   = {{SpatialVLA}: Exploring Spatial Representations for {Visual-Language-Action} Model},
  journal = {RSS},
  year    = {2025}
}

@article{LLaVA-Mini-ICLR-2025,
  author  = {Zhang, Shaolei and Fang, Qingkai and Yang, Zhe and Feng, Yang},
  title   = {{LLaVA-Mini}: Efficient Image and Video Large Multimodal Models with One Vision Token},
  journal = {ICLR},
  year    = {2025}
}

@article{EMMA-arXiv-2024,
  author  = {Hwang, Jyh-Jing and Xu, Runsheng and Lin, Hubert and Hung, Wei-Chih and Ji, Jingwei and Choi, Kristy and Huang, Di and He, Tong and Covington, Paul and Sapp, Benjamin and Zhou, Yin and Guo, James and Anguelov, Dragomir and Tan, Mingxing},
  title   = {{EMMA}: End-to-End Multimodal Model for Autonomous Driving},
  journal = {arXiv preprint arXiv:2410.23262},
  year    = {2024}
}

@article{OpenEMMA-WACV-2024,
  author  = {Xing, Shuo and Qian, Chengyuan and Wang, Yuping and Hua, Hongyuan and Tian, Kexin and Zhou, Yang and Tu, Zhengzhong},
  title   = {{OpenEMMA}: Open-Source Multimodal Model for End-to-End Autonomous Driving},
  journal = {WACV Workshops},
  pages   = {911-919},
  year    = {2024}
}

@inproceedings{uniAD-CVPR-2023,
  title={Planning-oriented autonomous driving},
  author={Hu, Yihan and Yang, Jiazhi and Chen, Li and Li, Keyu and Sima, Chonghao and Zhu, Xizhou and Chai, Siqi and Du, Senyao and Lin, Tianwei and Wang, Wenhai and others},
  booktitle={CVPR},
  pages={17853--17862},
  year={2023}
}

@inproceedings{omnidriveQformer3d-CVPR-2025,
  title={Omnidrive: A holistic vision-language dataset for autonomous driving with counterfactual reasoning},
  author={Wang, Shihao and Yu, Zhiding and Jiang, Xiaohui and Lan, Shiyi and Shi, Min and Chang, Nadine and Kautz, Jan and Li, Ying and Alvarez, Jose M},
  booktitle={CVPR},
  pages={22442--22452},
  year={2025}
}

@article{Qwen-arXiv-2023,
  title={Qwen technical report},
  author={Bai, Jinze and Bai, Shuai and Chu, Yunfei and Cui, Zeyu and Dang, Kai and Deng, Xiaodong and Fan, Yang and Ge, Wenbin and Han, Yu and Huang, Fei and others},
  journal={arXiv preprint arXiv:2309.16609},
  year={2023}
}

@article{LLaMA-arXiv-2023,
  title={Llama: Open and efficient foundation language models},
  author={Touvron, Hugo and Lavril, Thibaut and Izacard, Gautier and Martinet, Xavier and Lachaux, Marie-Anne and Lacroix, Timoth{\'e}e and Rozi{\`e}re, Baptiste and Goyal, Naman and Hambro, Eric and Azhar, Faisal and others},
  journal={arXiv preprint arXiv:2302.13971},
  year={2023}
}

@article{Senna-arXiv-2024,
  title={Senna: Bridging large vision-language models and end-to-end autonomous driving},
  author={Jiang, Bo and Chen, Shaoyu and Liao, Bencheng and Zhang, Xingyu and Yin, Wei and Zhang, Qian and Huang, Chang and Liu, Wenyu and Wang, Xinggang},
  journal={arXiv preprint arXiv:2410.22313},
  year={2024}
}

@inproceedings{DiffusionDrive-CVPR-2025,
  title={Diffusiondrive: Truncated diffusion model for end-to-end autonomous driving},
  author={Liao, Bencheng and Chen, Shaoyu and Yin, Haoran and Jiang, Bo and Wang, Cheng and Yan, Sixu and Zhang, Xinbang and Li, Xiangyu and Zhang, Ying and Zhang, Qian and others},
  booktitle={CVPR},
  pages={12037--12047},
  year={2025}
}

@inproceedings{CLIP-ICML-2021,
  title={Learning transferable visual models from natural language supervision},
  author={Radford, Alec and Kim, Jong Wook and Hallacy, Chris and Ramesh, Aditya and Goh, Gabriel and Agarwal, Sandhini and Sastry, Girish and Askell, Amanda and Mishkin, Pamela and Clark, Jack and others},
  booktitle={ICML},
  pages={8748--8763},
  year={2021},
  organization={PmLR}
}

@article{bevformer-TPAMI-2024,
  title={Bevformer: learning bird's-eye-view representation from lidar-camera via spatiotemporal transformers},
  author={Li, Zhiqi and Wang, Wenhai and Li, Hongyang and Xie, Enze and Sima, Chonghao and Lu, Tong and Yu, Qiao and Dai, Jifeng},
  journal={IEEE TPAMI},
  year={2024},
  publisher={IEEE}
}

@inproceedings{LSS-ECCV-2020,
  title={Lift, splat, shoot: Encoding images from arbitrary camera rigs by implicitly unprojecting to 3d},
  author={Philion, Jonah and Fidler, Sanja},
  booktitle={ECCV},
  pages={194--210},
  year={2020},
  organization={Springer}
}

@inproceedings{bevdepth-AAAI-2023,
  title={Bevdepth: Acquisition of reliable depth for multi-view 3d object detection},
  author={Li, Yinhao and Ge, Zheng and Yu, Guanyi and Yang, Jinrong and Wang, Zengran and Shi, Yukang and Sun, Jianjian and Li, Zeming},
  booktitle={AAAI},
  volume={37},
  number={2},
  pages={1477--1485},
  year={2023}
}

@misc{LightVLA-arXiv-2025,
      title={The Better You Learn, The Smarter You Prune: Towards Efficient Vision-language-action Models via Differentiable Token Pruning}, 
      author={Titong Jiang and Xuefeng Jiang and Yuan Ma and Xin Wen and Bailin Li and Kun Zhan and Peng Jia and Yahui Liu and Sheng Sun and Xianpeng Lang},
      year={2025},
      eprint={2509.12594},
      archivePrefix={arXiv},
      primaryClass={cs.RO},
      url={https://arxiv.org/abs/2509.12594}, 
}

@article{FastDriveVLA-arXiv-2025,
  title={FastDriveVLA: Efficient End-to-End Driving via Plug-and-Play Reconstruction-based Token Pruning},
  author={Cao, Jiajun and Zhang, Qizhe and Jia, Peidong and Zhao, Xuhui and Lan, Bo and Zhang, Xiaoan and Wei, Xiaobao and Chen, Sixiang and Li, Zhuo and Wang, Yang and others},
  journal={arXiv preprint arXiv:2507.23318},
  year={2025}
}

@inproceedings{DivPrune-CVPR-2025,
  title={Divprune: Diversity-based visual token pruning for large multimodal models},
  author={Alvar, Saeed Ranjbar and Singh, Gursimran and Akbari, Mohammad and Zhang, Yong},
  booktitle={CVPR},
  pages={9392--9401},
  year={2025}
}

@misc{InternVLA-N1-arXiv-2025,
    title = {{InternVLA-N1: An} Open Dual-System Navigation Foundation Model with Learned Latent Plans},
    author = {InternVLA-N1 Team},
    year = {2025},
    booktitle={arXiv},
}

@inproceedings{foundationstereo-CVPR-2025,
  title={Foundationstereo: Zero-shot stereo matching},
  author={Wen, Bowen and Trepte, Matthew and Aribido, Joseph and Kautz, Jan and Gallo, Orazio and Birchfield, Stan},
  booktitle={CVPR},
  pages={5249--5260},
  year={2025}
}

@inproceedings{IGEVstereo-CVPR-2023,
  title={Iterative geometry encoding volume for stereo matching},
  author={Xu, Gangwei and Wang, Xianqi and Ding, Xiaohuan and Yang, Xin},
  booktitle={CVPR},
  pages={21919--21928},
  year={2023}
}

@inproceedings{psmnet-CVPR-2018,
  title={Pyramid stereo matching network},
  author={Chang, Jia-Ren and Chen, Yong-Sheng},
  booktitle={CVPR},
  pages={5410--5418},
  year={2018}
}

@inproceedings{planedepth-CVPR-2023,
  title={Planedepth: Self-supervised depth estimation via orthogonal planes},
  author={Wang, Ruoyu and Yu, Zehao and Gao, Shenghua},
  booktitle={CVPR},
  pages={21425--21434},
  year={2023}
}

@inproceedings{DPT-CVPR-2021,
  title={Vision transformers for dense prediction},
  author={Ranftl, Ren{\'e} and Bochkovskiy, Alexey and Koltun, Vladlen},
  booktitle={CVPR},
  pages={12179--12188},
  year={2021}
}

@inproceedings{metric3d-ICCV-2023,
  title={Metric3d: Towards zero-shot metric 3d prediction from a single image},
  author={Yin, Wei and Zhang, Chi and Chen, Hao and Cai, Zhipeng and Yu, Gang and Wang, Kaixuan and Chen, Xiaozhi and Shen, Chunhua},
  booktitle={ICCV},
  pages={9043--9053},
  year={2023}
}

@inproceedings{monodepth2-CVPR-2019,
  title={Digging into self-supervised monocular depth estimation},
  author={Godard, Cl{\'e}ment and Mac Aodha, Oisin and Firman, Michael and Brostow, Gabriel J},
  booktitle={CVPR},
  pages={3828--3838},
  year={2019}
}

@inproceedings{depthanythingv2-NeurIPS-2024,
  title={Depth anything v2},
  author={Yang, Lihe and Kang, Bingyi and Huang, Zilong and Zhao, Zhen and Xu, Xiaogang and Feng, Jiashi and Zhao, Hengshuang},
  booktitle={NeuIPS},
  volume={37},
  pages={21875--21911},
  year={2024}
}

@misc{zoedepth-arxiv-2023,
      title={ZoeDepth: Zero-shot Transfer by Combining Relative and Metric Depth}, 
      author={Shariq Farooq Bhat and Reiner Birkl and Diana Wofk and Peter Wonka and Matthias Müller},
      year={2023},
      eprint={2302.12288},
      archivePrefix={arXiv},
      primaryClass={cs.CV},
      url={https://arxiv.org/abs/2302.12288}, 
}

@misc{dinov3-arxiv-2025,
  title={{DINOv3}},
  author={Sim{\'e}oni, Oriane and Vo, Huy V. and Seitzer, Maximilian and Baldassarre, Federico and Oquab, Maxime and Jose, Cijo and Khalidov, Vasil and Szafraniec, Marc and Yi, Seungeun and Ramamonjisoa, Micha{\"e}l and Massa, Francisco and Haziza, Daniel and Wehrstedt, Luca and Wang, Jianyuan and Darcet, Timoth{\'e}e and Moutakanni, Th{\'e}o and Sentana, Leonel and Roberts, Claire and Vedaldi, Andrea and Tolan, Jamie and Brandt, John and Couprie, Camille and Mairal, Julien and J{\'e}gou, Herv{\'e} and Labatut, Patrick and Bojanowski, Piotr},
  year={2025},
  eprint={2508.10104},
  archivePrefix={arXiv},
  primaryClass={cs.CV},
  url={https://arxiv.org/abs/2508.10104},
}

@article{worldmodels-survey-arXiv-2025,
  title={A survey of world models for autonomous driving},
  author={Feng, Tuo and Wang, Wenguan and Yang, Yi},
  journal={arXiv preprint arXiv:2501.11260},
  year={2025}
}

@article{driveDPO-arxiv-2025,
  title={DriveDPO: Policy Learning via Safety DPO For End-to-End Autonomous Driving},
  author={Shang, Shuyao and Chen, Yuntao and Wang, Yuqi and Li, Yingyan and Zhang, Zhaoxiang},
  journal={arXiv preprint arXiv:2509.17940},
  year={2025}
}

@misc{cosmos-transfer1,
      title={Cosmos-Transfer1: Conditional World Generation with Adaptive Multimodal Control}, 
      author={NVIDIA and : and Hassan Abu Alhaija and Jose Alvarez and Maciej Bala and Tiffany Cai and Tianshi Cao and Liz Cha and Joshua Chen and Mike Chen and Francesco Ferroni and Sanja Fidler and Dieter Fox and Yunhao Ge and Jinwei Gu and Ali Hassani and Michael Isaev and Pooya Jannaty and Shiyi Lan and Tobias Lasser and Huan Ling and Ming-Yu Liu and Xian Liu and Yifan Lu and Alice Luo and Qianli Ma and Hanzi Mao and Fabio Ramos and Xuanchi Ren and Tianchang Shen and Xinglong Sun and Shitao Tang and Ting-Chun Wang and Jay Wu and Jiashu Xu and Stella Xu and Kevin Xie and Yuchong Ye and Xiaodong Yang and Xiaohui Zeng and Yu Zeng},
      year={2025},
      eprint={2503.14492},
      archivePrefix={arXiv},
      primaryClass={cs.CV},
      url={https://arxiv.org/abs/2503.14492}, 
}

@article{unidepthv2,
  title={Unidepthv2: Universal monocular metric depth estimation made simpler},
  author={Piccinelli, Luigi and Sakaridis, Christos and Yang, Yung-Hsu and Segu, Mattia and Li, Siyuan and Abbeloos, Wim and Van Gool, Luc},
  journal={arXiv preprint arXiv:2502.20110},
  year={2025}
}

@article{depthanything3-arXiv-2025,
  title={Depth Anything 3: Recovering the Visual Space from Any Views},
  author={Lin, Haotong and Chen, Sili and Liew, Jun Hao and Chen, Donny Y. and Li, Zhenyu and Shi, Guang and Feng, Jiashi and Kang, Bingyi},
  journal={arXiv preprint arXiv:2511.10647},
  year={2025}
}

@inproceedings{Bench2Drive,
  title={Bench2Drive: Towards Multi-Ability Benchmarking of Closed-Loop End-To-End Autonomous Driving},
  author={Xiaosong Jia and Zhenjie Yang and Qifeng Li and Zhiyuan Zhang and Junchi Yan},
  booktitle={NeurIPS},
  year={2024}
}

@inproceedings{navsim-NeurIPS-2024,
  title={{NAVSIM}: Data-Driven Non-Reactive Autonomous Vehicle Simulation and Benchmarking},
  author={Dauner, Daniel and Hallgarten, Marcel and Li, Tianyu and Weng, Xinshuo and Huang, Zhiyu and Yang, Zetong and Li, Hongyang and Gilitschenski, Igor and Ivanovic, Boris and Pavone, Marco and Geiger, Andreas and Chitta, Kashyap},
  booktitle={NeurIPS},
  year={2024}
}

@article{transfuser-PAMI-2023,
  title={{TransFuser}: Imitation with Transformer-Based Sensor Fusion for Autonomous Driving},
  author={Chitta, Kashyap and Prakash, Aditya and Jaeger, Bernhard and Yu, Zehao and Renz, Katrin and Geiger, Andreas},
  journal={IEEE Transactions on Pattern Analysis and Machine Intelligence (TPAMI)},
  volume={45},
  number={11},
  pages={12878--12895},
  year={2023}
}

@article{hydraMDP-CVPR-2024,
  title={{Hydra-MDP}: End-to-End Multimodal Planning with Multi-Target Hydra-Distillation},
  author={Li, Zhenxin and Li, Kailin and Wang, Shihao and Lan, Shiyi and Yu, Zhiding and Ji, Yishen and Li, Zhiqi and Zhu, Ziyue and Kautz, Jan and Wu, Zuxuan and Jiang, Yu-Gang and Alvarez, Jose M.},
  journal={arXiv preprint arXiv:2406.06978},
  year={2024}
}

@inproceedings{AutoVLA-NeurIPS-2025,
  title     = {{AutoVLA}: A Vision-Language-Action Model for End-to-End Autonomous Driving with Adaptive Reasoning and Reinforcement Fine-Tuning},
  author    = {Zhou, Zewei and Cai, Tianhui and Zhao, Seth Z. and Zhang, Yun and Wang, Zhiyu and Wang, Tianchen and Ma, Yinhai and Ma, Jiaqi},
  booktitle = {Advances in Neural Information Processing Systems (NeurIPS)},
  year      = {2025}
}

@article{LatentVLA-arXiv-2026,
  title={LatentVLA: Efficient Vision-Language Models for Autonomous Driving via Latent Action Prediction},
  author={Xie, Chengen and Sun, Bin and Li, Tianyu and Wu, Junjie and Hao, Zhihui and Lang, XianPeng and Li, Hongyang},
  journal={arXiv preprint arXiv:2601.05611},
  year={2026}
}

@article{UniWorld-VLA-arXiv-2026,
  title={{Uni-World VLA}: Interleaved World Modeling and Planning for Autonomous Driving},
  author={Liu, Qiqi and Xu, Huan and Li, Jingyu and Sun, Bin and Hao, Zhihui and She, Dangen and Zhu, Xiatian and Zhang, Li},
  journal={arXiv preprint arXiv:2603.27287},
  year={2026}
}

@article{Centaur-arXiv-2025,
  title={Centaur: Robust End-to-End Autonomous Driving with Test-Time Training},
  author={Sima, Chonghao and Chitta, Kashyap and Yu, Zhiding and Lan, Shiyi and Luo, Ping and Geiger, Andreas and Li, Hongyang and Alvarez, Jose M.},
  journal={arXiv preprint arXiv:2503.11650},
  year={2025}
}

@inproceedings{MPA-NeurIPS-2025,
  title={Model-Based Policy Adaptation for Closed-Loop End-to-End Autonomous Driving},
  author={Lin, Haohong and Zhang, Yunzhi and Ding, Wenhao and Wu, Jiajun and Zhao, Ding},
  booktitle={Advances in Neural Information Processing Systems},
  year={2025}
}

@inproceedings{DiffRefiner-AAAI-2026,
  title={DiffRefiner: Coarse to Fine Trajectory Planning via Diffusion Refinement with Semantic Interaction for End to End Autonomous Driving},
  author={Yin, Liuhan and Ju, Runkun and Guo, Guodong and Cheng, Erkang},
  booktitle={Proceedings of the AAAI Conference on Artificial Intelligence},
  year={2026}
}

@article{TOAD-arXiv-2026,
  title={Test-Time Trajectory Optimization for Autonomous Driving},
  author={Xu, Yihong and Zablocki, Eloi and Yin, Yuan and Ramzi, Elias and Kirby, Ellington and Boulch, Alexandre and Cord, Matthieu},
  journal={arXiv preprint arXiv:2606.07170},
  year={2026}
}

@article{BridgeSim-arXiv-2026,
  title={BridgeSim: Unveiling the Open-Loop--Closed-Loop Gap in End-to-End Autonomous Driving},
  author={Zhao, Seth Z. and Wang, Luobin and Ruan, Hongwei and Bao, Yuxin and Chen, Yilan and Leng, Ziyang and Ravichandran, Abhijit and He, Honglin and Zhou, Zewei and Han, Xu and Peri, Abhishek and Huang, Zhiyu and Desai, Pranav and Christensen, Henrik and Ma, Jiaqi and Zhou, Bolei},
  journal={arXiv preprint arXiv:2604.10856},
  year={2026}
}

@article{RoboDriveVLM-arXiv-2025,
  title={RoboDriveVLM: A Novel Benchmark and Baseline towards Robust Vision-Language Models for Autonomous Driving},
  author={Liao, Dacheng and Qi, Mengshi and Shu, Peng and Zhang, Zhining and Lin, Yuxin and Liu, Liang and Ma, Huadong},
  journal={arXiv preprint arXiv:2512.01300},
  year={2025}
}

@inproceedings{T4P-CVPR-2024,
  title={T4P: Test-Time Training of Trajectory Prediction via Masked Autoencoder and Actor-Specific Token Memory},
  author={Park, Daehee and Jeong, Jaeseok and Yoon, Sung-Hoon and Jeong, Jaewoo and Yoon, Kuk-Jin},
  booktitle={Proceedings of the IEEE/CVF Conference on Computer Vision and Pattern Recognition},
  pages={15065--15076},
  year={2024}
}

@inproceedings{MetaDAT-ICRA-2026,
  title={MetaDAT: Generalizable Trajectory Prediction via Meta Pre-Training and Data-Adaptive Test-Time Updating},
  author={Wang, Yuning and Zhang, Pu and He, Yuan and Wang, Ke and Xue, Jianru},
  booktitle={IEEE International Conference on Robotics and Automation},
  year={2026}
}

@article{EVOLVEVLA-arXiv-2025,
  title={EVOLVE-VLA: Test-Time Training from Environment Feedback for Vision-Language-Action Models},
  author={Bai, Zechen and Gao, Chen and Shou, Mike Zheng},
  journal={arXiv preprint arXiv:2512.14666},
  year={2025}
}

@article{TTVLA-arXiv-2026,
  title={On-the-Fly VLA Adaptation via Test-Time Reinforcement Learning},
  author={Liu, Changyu and Liu, Yiyang and Wang, Taowen and Zhuang, Qiao and Liang, James Chenhao and Yang, Wenhao and Xu, Renjing and Wang, Qifan and Liu, Dongfang and Han, Cheng},
  journal={arXiv preprint arXiv:2601.06748},
  year={2026}
}

@article{TTTDiscover-arXiv-2026,
  title={Learning to Discover at Test Time},
  author={Yuksekgonul, Mert and Koceja, Daniel and Li, Xinhao and Bianchi, Federico and McCaleb, Jed and Wang, Xiaolong and Kautz, Jan and Choi, Yejin and Zou, James and Sun, Yu},
  journal={arXiv preprint arXiv:2601.16175},
  year={2026}
}

@misc{JEPA-LeCun-2022,
  title        = {A Path Towards Autonomous Machine Intelligence},
  author       = {LeCun, Yann},
  howpublished = {OpenReview},
  note         = {Version 0.9.2},
  year         = {2022}
}

@article{VJEPA2-arXiv-2025,
  title   = {{V-JEPA 2}: Self-Supervised Video Models Enable Understanding, Prediction and Planning},
  author  = {Assran, Mido and Bardes, Adrien and Fan, David and Garrido, Quentin and Howes, Russell and Komeili, Mojtaba and Muckley, Matthew and Rizvi, Ammar and others},
  journal = {arXiv preprint arXiv:2506.09985},
  year    = {2025}
}

@article{HDVO-TIV-2026,
  title   = {{HDVO}: Hybrid Dense Direct Visual Odometry},
  author  = {Liu, Ziming and Malis, Ezio and Martinet, Philippe},
  journal = {IEEE Transactions on Intelligent Vehicles},
  volume  = {11},
  number  = {8},
  year    = {2026},
  doi     = {10.1109/TIV.2026.3708447}
}

@inproceedings{HybridStereoVO-IROS-2022,
  title     = {A New Dense Hybrid Stereo Visual Odometry Approach},
  author    = {Liu, Ziming and Malis, Ezio and Martinet, Philippe},
  booktitle = {IROS},
  pages     = {6998--7003},
  year      = {2022},
  doi       = {10.1109/IROS47612.2022.9981814}
}

@inproceedings{FastWeights-NeurIPS-2016,
  title     = {Using Fast Weights to Attend to the Recent Past},
  author    = {Ba, Jimmy and Hinton, Geoffrey E. and Mnih, Volodymyr and Leibo, Joel Z. and Ionescu, Catalin},
  booktitle = {NeurIPS},
  year      = {2016}
}

@inproceedings{TTT-ICML-2020,
  title     = {Test-Time Training with Self-Supervision for Generalization under Distribution Shifts},
  author    = {Sun, Yu and Wang, Xiaolong and Liu, Zhuang and Miller, John and Efros, Alexei and Hardt, Moritz},
  booktitle = {ICML},
  pages     = {9229--9248},
  year      = {2020}
}

@inproceedings{TTTPP-NeurIPS-2021,
  title     = {{TTT++}: When Does Self-Supervised Test-Time Training Fail or Thrive?},
  author    = {Liu, Yuejiang and Kothari, Parth and van Delft, Bastien Germain and Bellot-Gurlet, Baptiste and Mordan, Taylor and Alahi, Alexandre},
  booktitle = {NeurIPS},
  year      = {2021}
}

@inproceedings{TTTMAE-NeurIPS-2022,
  title     = {Test-Time Training with Masked Autoencoders},
  author    = {Gandelsman, Yossi and Sun, Yu and Chen, Xinlei and Efros, Alexei A.},
  booktitle = {NeurIPS},
  year      = {2022}
}

@article{TTTVideo-JMLR-2025,
  title   = {Test-Time Training on Video Streams},
  author  = {Wang, Renhao and Sun, Yu and Tandon, Arnuv and Gandelsman, Yossi and Chen, Xinlei and Efros, Alexei A. and Wang, Xiaolong},
  journal = {Journal of Machine Learning Research},
  volume  = {26},
  number  = {9},
  pages   = {1--29},
  year    = {2025}
}

@article{TTTLayers-arXiv-2024,
  title   = {Learning to (Learn at Test Time): {RNNs} with Expressive Hidden States},
  author  = {Sun, Yu and Li, Xinhao and Dalal, Karan and Xu, Jiarui and Vikram, Arjun and Zhang, Genghan and Dubois, Yann and Chen, Xinlei and Wang, Xiaolong and Koyejo, Sanmi and Hashimoto, Tatsunori and Guestrin, Carlos},
  journal = {arXiv preprint arXiv:2407.04620},
  year    = {2024}
}

@inproceedings{Titans-NeurIPS-2025,
  title     = {Titans: Learning to Memorize at Test Time},
  author    = {Behrouz, Ali and Zhong, Peilin and Mirrokni, Vahab},
  booktitle = {NeurIPS},
  year      = {2025}
}

@article{RoboTTT-arXiv-2026,
  title   = {{RoboTTT}: Context Scaling for Robot Policies},
  author  = {Jiang, Yunfan and Chebotar, Yevgen and others},
  journal = {arXiv preprint arXiv:2607.15275},
  year    = {2026}
}

@article{T2Mem-arXiv-2026,
  title   = {{T$^2$Mem}: Learning Test-Time Memory for Robotics},
  author  = {Liu, Yize and Huang, Huang and Hong, Yining and Du, Zijian and Cao, Zhi and Fei-Fei, Li and Wu, Jiajun},
  journal = {arXiv preprint arXiv:2609.36720},
  year    = {2026}
}

@inproceedings{MT3-AISTATS-2022,
  title     = {{MT3}: Meta Test-Time Training for Self-Supervised Test-Time Adaption},
  author    = {Bartler, Alexander and B{\"u}hler, Andre and Wiewel, Felix and D{\"o}bler, Mario and Yang, Bin},
  booktitle = {AISTATS},
  year      = {2022}
}

@inproceedings{BANet-ICLR-2019,
  title     = {{BA-Net}: Dense Bundle Adjustment Networks},
  author    = {Tang, Chengzhou and Tan, Ping},
  booktitle = {ICLR},
  year      = {2019}
}

@inproceedings{DeepV2D-ICLR-2020,
  title     = {{DeepV2D}: Video to Depth with Differentiable Structure from Motion},
  author    = {Teed, Zachary and Deng, Jia},
  booktitle = {ICLR},
  year      = {2020}
}

@article{Cosmos-arXiv-2025,
  title   = {Cosmos World Foundation Model Platform for Physical {AI}},
  author  = {{NVIDIA} and Agarwal, Niket and Ali, Arslan and Bala, Maciej and Balaji, Yogesh and others},
  journal = {arXiv preprint arXiv:2501.03575},
  year    = {2025}
}

@inproceedings{L2O-NeurIPS-2016,
  title     = {Learning to Learn by Gradient Descent by Gradient Descent},
  author    = {Andrychowicz, Marcin and Denil, Misha and Gomez, Sergio and Hoffman, Matthew W. and Pfau, David and Schaul, Tom and Shillingford, Brendan and de Freitas, Nando},
  booktitle = {NeurIPS},
  year      = {2016}
}
}

\end{document}